\documentclass{article}

\usepackage{microtype}
\usepackage{graphicx}
\usepackage{subcaption}
\usepackage{booktabs} 

\usepackage{hyperref}
\usepackage{xurl}
\usepackage{nicefrac}

 \usepackage[preprint]{icml2026}

\usepackage{amsmath}
\usepackage{amssymb}
\usepackage{mathtools}
\usepackage{amsthm}
\usepackage[normalem]{ulem}
\usepackage{multirow}
\usepackage{enumitem}
\usepackage{fvextra}
\usepackage[capitalize,noabbrev]{cleveref}

\theoremstyle{plain}

\theoremstyle{definition}

\theoremstyle{remark}

\usepackage[textsize=tiny]{todonotes}

\usepackage{xcolor}

\newcommand{\BN}{{BitState}}

\newcommand{\round}{\operatorname{round}}
\newcommand{\clip}{\operatorname{clip}}
\newcommand{\sg}{\operatorname{sg}}
\newcommand{\mux}{\operatorname{mux}}
\newcommand{\softmax}{\operatorname{softmax}}

\newcommand{\V}{\mathcal{V}}
\newcommand{\Hset}{\mathcal{H}}
\newcommand{\R}{\mathbb{R}}
\newcommand{\Z}{\mathbb{Z}}

\newcommand{\NLL}{\operatorname{NLL}}

\icmltitlerunning{BitState: Language Modeling with Binary Parameters and Discrete States}

\begin{document}

\twocolumn[
\icmltitle{BitState: Language Modeling with Binary Parameters and Discrete States}


\icmlsetsymbol{equal}{*}

\begin{icmlauthorlist}
	\icmlauthor{Shiguang Wu}{thu}
	\icmlauthor{Quanming Yao}{thu}

\end{icmlauthorlist}

\icmlaffiliation{thu}{Department of Electronic Engineering, Tsinghua University}

\icmlcorrespondingauthor{Quanming Yao}{qyaoaa@tsinghua.edu.cn}

\icmlkeywords{Language modeling, finite-state automata, binary neural networks, efficient inference}

\vskip 0.3in
]



\printAffiliationsAndNotice{}  

\begin{abstract}
How far can a language model be simplified?
Low-bit language models reduce storage and computation but retain floating-point scaling or approximations to continuous nonlinearities. Departing from real-valued numerical representations, we treat information bits directly as learned discrete features over finite discrete states. We introduce \textbf{\BN{}}, an autoregressive finite-state language model whose every learned parameter is strictly 1-bit, built from a binary token codebook, binary transition matrices, and finite discrete memory. This architecture processes sequences in linear time, and its entire forward pass from token lookup to vocabulary scoring executes solely via bitwise logic and integer arithmetic, without floating-point operations or activation functions. Although non-differentiable, \BN{} is trained end-to-end on the autoregressive objective via straight-through estimation (STE). Across matched storage budgets and datasets, \BN{} simultaneously achieves the lowest validation loss and estimated arithmetic energy compared with existing baselines, establishing a clear Pareto frontier in predictive quality and computation cost. Mechanistic analyses show that its binary codebook and gated discrete states learn structured lexical representations and selectively retain context in sparse state coordinates.
\end{abstract}

\section{Introduction}
\label{sec:intro}

\setcounter{dbltopnumber}{2}
\renewcommand{\topfraction}{0.90}
\renewcommand{\dbltopfraction}{0.92}
\renewcommand{\floatpagefraction}{0.85}
\renewcommand{\dblfloatpagefraction}{0.85}
\renewcommand{\textfraction}{0.06}

The growing footprint and inference cost of language models have become central obstacles to deployment \citep{pope2023efficiently}. Quantization mitigates these costs by compressing weights to progressively fewer bits: post-training quantization (PTQ) methods quantize pretrained weights \citep{frantar2023gptq,lin2024awq}, while quantization-aware training (QAT) methods train directly with low-bit parameters, down to ternary or binary projections \citep{wang2023bitnet,ma2024bitnet}. 
Even with low-bit weights, quantized models keep computation organized around real-valued vectors, relying on floating-point scale factors, continuous activations, and smooth nonlinearities, or approximating them via integer lookup tables \citep{kim2021ibert,yu2022nnlut,hu2024illmefficientintegeronlyinference}. 
As learned coefficients shrink toward individual bits, a natural question arises: \emph{should language representations and state transitions themselves be learned directly in a discrete domain?}

\begin{figure}[!t]
\centering
\includegraphics[width=0.9\columnwidth]{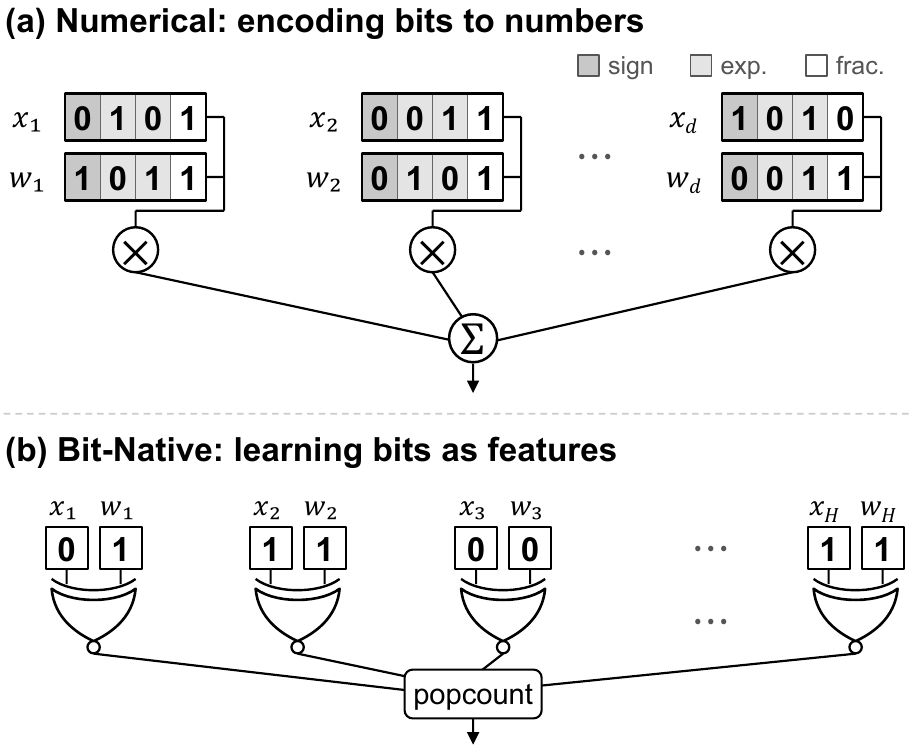}
\caption{\textbf{Bits as numerical encodings vs.\ learned features}: representation and arithmetic of $\langle x,w\rangle$. \textbf{(a)}~In numerical models, information bits serve to encode numbers (sign, exponent, fraction), and interact through numerical arithmetic ($\times, \Sigma$) involving alignment, scaling, carry propagation, normalization, and rounding. \textbf{(b)}~In bit-native models, information bits serve directly as learnable discrete features, and interact through bitwise logic and integer aggregation (popcount).}
\label{fig:paradigm}
\vspace{-20pt}
\end{figure}

The purpose of a language representation is to preserve distinctions between histories that matter for prediction. The irreducible requirement to distinguish $N$ predictive states is at least $\lceil\log_2N\rceil$ bits \citep{shannon1948communication}, while relying on floating-point systems to approximate real-valued arithmetic is not prescribed by this requirement. With the bit as the basic information unit of digital computers, binary features and coefficients provide a natural starting point for learning token representations and state transitions directly in a discrete domain (\cref{fig:paradigm}).

This perspective leads directly to a classical formulation, the \emph{finite-state automaton} (FSA) \citep{6771467,rabin1959finite}. In language modeling, each incoming token triggers a transition, and the resulting state determines the next-token distribution, collapsing contexts with identical continuation distributions to the same state \citep{shalizi2001computational,allauzen-etal-2003-generalized,pasti-etal-2024-l}. Parameterizing FSA transitions with a recurrent network \citep{cleeremans1989finite,zeng1994discrete,svete2023probabilistic} avoids enumerating an exponential state table and processes a length-$T$ sequence in $\mathcal O(T)$ work with $\mathcal O(1)$ memory. This makes the model very efficient in sequential processing complexity. Realizing such an automaton purely with 1-bit parameters, however, requires designs suitable for discrete weights and arithmetic, bounded yet selective state updates, and end-to-end optimization through hard discrete operators.

We introduce \textbf{\BN{}}, a finite-state language model implemented as a discrete recurrent network in which every learned parameter, including the shared token and decoding codebook, transition matrices, and initial states, is strictly 1-bit. Central to \BN{} is decoupling parameter precision from state resolution: strictly 1-bit coefficients specify a compact transition program and free bit budget for wide binary features, while bounded multi-level discrete states with selective gates provide enough dynamic range to retain and update context. State transitions and tied vocabulary scoring execute exclusively via bitwise logic, population counts, and bounded integer arithmetic without floating-point operations or activation functions, while a softmax decoder supplies only the training objective and sampling probabilities. Trained end-to-end on TinyStories and WikiText-103 via straight-through estimation (STE) \citep{bengio2013ste}, \BN{} outperforms full-precision, PTQ, and QAT baselines across different architectures and matched storage budgets at substantially lower estimated arithmetic cost. For example, at a matched 128-Mbit budget, \BN{} lowers validation NLL by $0.14$--$0.24$ nats over BitNet b1.58 and by $0.18$--$0.30$ nats over a full-precision Transformer while requiring $2.7\times$ and $9.3\times$ less estimated arithmetic energy, respectively. Controlled ablations isolate the roles of 1-bit weight allocation, discrete state resolution, and gating, and mechanistic analyses reveal semantic structure in the binary codebook and sparse gate-protected factual memory.

Our primary contributions are:
\begin{itemize}[leftmargin=*,nosep]
\item \textbf{Purely discrete formulation.} We formulate autoregressive language modeling with strictly 1-bit parameters and bounded multi-level discrete states, eliminating floating-point scaling and continuous activations during inference.
\item \textbf{Multi-level discrete gated recurrence.} We design a reset-after discrete gated transition with exact keep/write endpoints over multi-level discrete states, whose uniform integer realization enables exact floating-point-free execution while remaining monotone and directly trainable end to end via STE.
\item \textbf{Empirical and mechanistic validation.} \BN{} establishes a strong quality--cost Pareto frontier across matched budgets, supported by controlled ablations and mechanistic evidence of sparse discrete state retention.
\end{itemize}

\section{Related Work}
\label{sec:related}

\paragraph{Efficient Sequence Architectures.}
To avoid the quadratic cost of standard Transformers \citep{vaswani2017attention}, sparse attention \citep{zaheer2020bigbird} and FlashAttention \citep{dao2022flash} reduce token interactions or memory I/O, while linear attention \citep{katharopoulos2020linear} and state-space models such as Mamba through Mamba-3 \citep{gu2024mamba,dao2024ssm,lahoti2026mamba3} achieve linear-time modeling via structured recurrences. Classical and modern RNNs, including LSTMs, GRUs \citep{hochreiter1997lstm,cho2014gru}, RWKV \citep{peng2023rwkv}, xLSTM \citep{beck2025xlstm}, TTT \citep{sun2025ttt}, and simplified variants such as minLSTM and minGRU \citep{feng2024minrnn}, similarly process length-$T$ sequences in $\mathcal{O}(T)$ work with $\mathcal{O}(1)$ memory per token. Unlike \BN{}, however, these architectures all operate over floating-point parameters and continuous hidden states.

\paragraph{Low-Bit Language Models.}
Post-training quantization methods such as GPTQ, AWQ, and QuIP\# \citep{frantar2023gptq,lin2024awq,tseng2024quip}, alongside quantization-aware training \citep{jacob2018qat,liu2018bllm} and ternary/binary models such as BitNet and BitNet b1.58 \citep{wang2023bitnet,ma2024bitnet}, shrink weight footprints significantly. To further reduce arithmetic cost, I-BERT \citep{kim2021ibert}, NN-LUT \citep{yu2022nnlut}, and I-LLM \citep{hu2024illmefficientintegeronlyinference} approximate continuous nonlinearities with integer operations or lookup tables, while MatMul-free LM \citep{zhu2024matmulfree} pairs ternary weights with gated recurrence. Because these approaches remain rooted in numerical representations, they still require either dequantization into floating point or numerical approximations to smooth functions, which \BN{} avoids altogether.

\paragraph{Finite-State Automata and Discrete Recurrent Networks.}
Automata theory formalizes sequential computation via finite states and input-driven transitions \citep{6771467,rabin1959finite}, and its link to RNNs has long been studied from grammatical inference \citep{cleeremans1989finite,zeng1994discrete} to minimal automaton learning \citep{aichernig2024minimal} and state extraction \citep{koul2019finite}. In language modeling, \citet{svete2023probabilistic} and \citet{svete2024lower} analyze RNNs through probabilistic finite-state automata and precision lower bounds, while RDDLGN \citep{buehrer2025logic} extends differentiable Boolean logic gates to sequences. Yet practical large-vocabulary autoregressive LMs built explicitly as discrete FSAs with 1-bit parameters remain largely unexplored.

\paragraph{Binary Neural Networks.}
Early binary networks established straight-through training with latent real weights \citep{courbariaux2015binaryconnect,courbariaux2016bnn} and XNOR--popcount convolutions \citep{rastegari2016xnor}, followed by real-valued shortcuts, learned shifts, and specialized optimizers \citep{liu2018bireal,liu2020reactnet,helwegen2019latent}. In language tasks, \citet{liu2018bllm} binarize LSTM weights while retaining continuous scales and biases, and BiBERT \citep{qin2022bibertaccuratefullybinarized} binarizes BERT weights and activations but keeps floating-point scales as well as full-precision embeddings and classifiers, while Binary Normalized networks \citep{cabral2025binary} apply 0/1 thresholding to transformer weights and embeddings but retain continuous activations and attention. By contrast, \BN{} learns a purely 1-bit autoregressive language model, including the tied codebook and readout, over discrete states without learned scales.

\section{Method: \BN{}}
\label{sec:method}

\subsection{Finite-State Language Model Formulation}
\label{sec:formulation}

Following the automata characterization of statistical and recurrent language models~\citep{allauzen-etal-2003-generalized,svete2023probabilistic,svete2024lower}, let $\V=\{1,\ldots,V\}$ be a finite vocabulary and $u_{1:T}\in\V^T$ a token sequence. A finite-state language model is a deterministic machine $\mathcal A=\langle\V,\Hset,h_0,\delta,\lambda\rangle$ with finite state space $\Hset$, initial state $h_0\in\Hset$, transition $\delta:\Hset\times\V\to\Hset$, and state-to-logit readout $\lambda:\Hset\to\R^V$. Reading $u_t$ updates the state and scores the next token:
\begin{equation}
	h_t=\delta(h_{t-1},u_t),\qquad s_t=\lambda(h_t).
	\label{eq:state-general}
\end{equation}
A fixed decoder $\mathcal D:\R^V\to\Delta(\V)$ maps scores $s_{t-1}$ to next-token probabilities, defining the autoregressive distribution
\begin{equation}
p_{\mathcal A}(u_{1:T})
=\prod\nolimits_{t=1}^{T}\mathcal D\!\left(\lambda(h_{t-1})\right)_{u_t}.
\label{eq:autoregressive-fsa}
\end{equation}
Equivalently, any two prefixes reaching the same state induce identical continuation distributions, allowing unbounded sequence lengths to be processed within a fixed state space.

\begin{figure*}[!t]
\centering
\vspace{-5pt}
\includegraphics[width=0.9\textwidth]{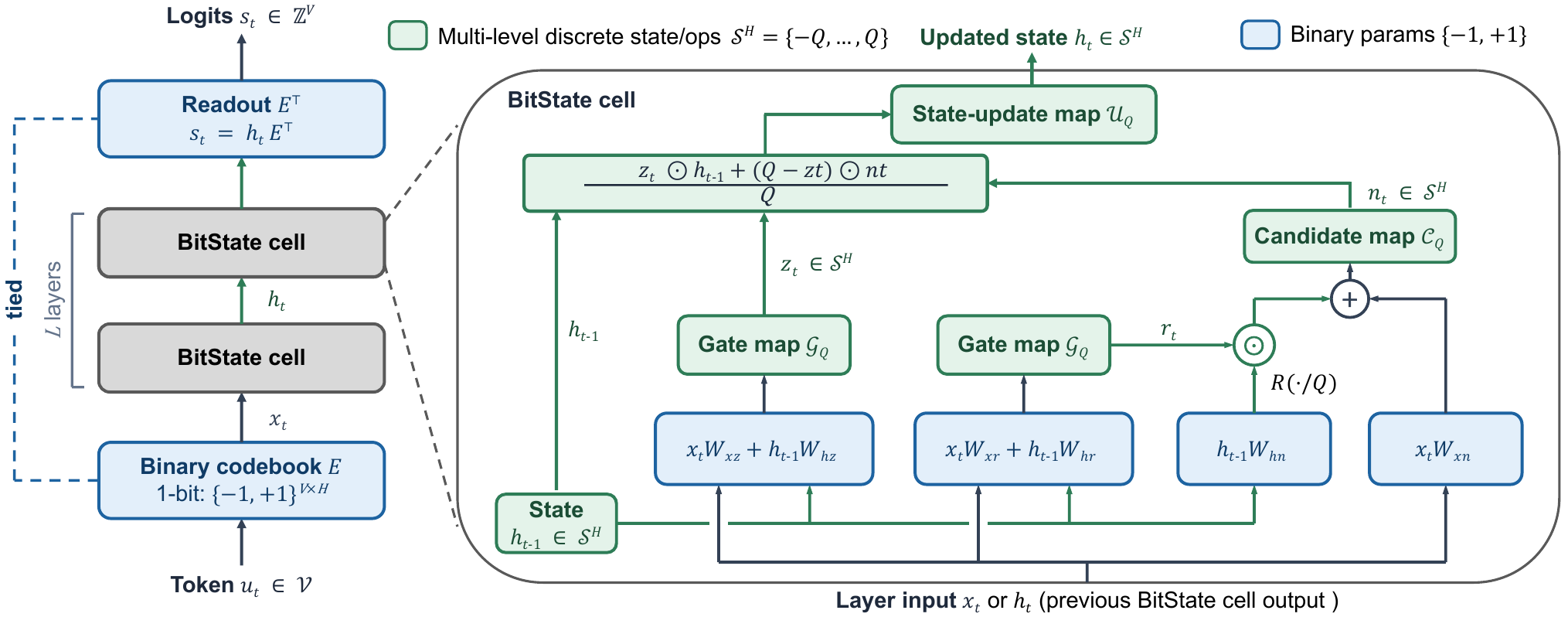}
\caption{\textbf{Architecture of \BN{}.} All learnable parameters are strictly in 1-bit. The feeding-forward process does not involve floating-point operations.}
\label{fig:architecture}
\vspace{-10pt}
\end{figure*}

Learning a finite-state language model with strictly 1-bit parameters poses three challenges. 
\begin{itemize}
\item How can a fixed parameter budget support a wide state representation?

\item  How can a finite discrete recurrence retain and selectively update context?
\item  How can binary parameters be optimized end to end through hard discrete transitions?
\end{itemize}

\subsection{State Capacity with 1-Bit Parameters}
\label{sec:param-state}

\BN{} (\cref{fig:architecture}) decouples parameter precision from state resolution. One-bit parameters allow a wider state under a fixed parameter budget, while the state range $Q$ independently sets the number of levels per coordinate. A state is a width-$H$ vector over a bounded multi-level discrete alphabet $\mathcal S=\{-Q,\ldots,Q\}\subset\Z$ ($Q\ge 1$), giving $(2Q+1)^H$ nominal states in $\Hset=\mathcal S^H$. Each state occupies $bH$ persistent bits, where $b=\lceil\log_2(2Q+1)\rceil$. For a single layer, the shared binary token codebook $E$, binary initial state $h_0$, and six binary transition matrices form the parameter set
\begin{equation}
	\theta=\{E,h_0\}\cup\{W_{xq},W_{hq}:q\in\{z,r,n\}\},
	\label{eq:params}
\end{equation}
where $E\in\{-1,+1\}^{V\times H}$, $h_0\in\{-1,+1\}^H$, and $W_{xq},W_{hq}\in\{-1,+1\}^{H\times H}$. Token $u_t$ retrieves $x_t=E[u_t]$, and the same codebook provides the tied readout $\lambda_\theta(h)=hE^\top$, removing separate input and output tables.

An $L$-layer model shares $E$ across layers and assigns each layer six transition matrices and a binary initial state, storing
\begin{equation}
\vspace{-5pt}
P_{\rm bits}=VH+L(6H^2+H)
\label{eq:actual-parameter-bits}
\vspace{-5pt}
\end{equation}
learned parameter bits, whereas $p$-bit parameters require $p$ times as many bits. Under a fixed storage budget $B$, 1-bit parameters therefore unlock roughly $p\times$ width when the codebook dominates and $\sqrt{p}\times$ width when transition matrices dominate (\cref{app:resource-budgets}). Increasing $H$ expands transition capacity and readout rank \citep{yang2018softmax}. 

Independently of $P_{\rm bits}$, raising $Q$ adds no parameter storage and increases state bit-width and bit-plane arithmetic only logarithmically in $Q$ ($b=\lceil\log_2(2Q+1)\rceil$), while expanding per-coordinate resolution from binary values to $2Q+1$ levels. Because width-$H$ binary inner products fluctuate at scale $\Theta(\sqrt{H})$, choosing $Q$ on the order of a few $\sqrt{H}$ (e.g., $Q=127$, fitting in a signed byte across our tested widths) provides sufficient dynamic range to resolve binary projections and graded state updates before diminishing returns set in. \Cref{sec:ablations} evaluates both parameter precision and state resolution.

\subsection{Discrete Gating for Selective State Updates}
\label{sec:discrete-transitions}
\label{sec:fsa-gru}
\label{sec:integer}

To retain and selectively update context, \BN{} uses a GRU-inspired \emph{reset-after} recurrence \citep{cho2014gru} driven by multi-level discrete reset and update gates. The reset gate modulates how prior memory contributes to a new candidate, while the update gate can preserve a state coordinate exactly, replace it with the candidate, or perform a graded discrete update between the two.

Let $R$ denote nearest-integer rounding (with a fixed tie convention) and $\odot$ elementwise multiplication. Using a discrete gate map $\mathcal G_Q:\Z\to\{0,\ldots,Q\}$, candidate map $\mathcal C_Q:\Z\to\mathcal S$, and state-update map $\mathcal U_Q:\R\to\mathcal S$, the transition $h_t=\delta_\theta(h_{t-1},u_t)$ updates the state via
\begin{align}
q_t&=\mathcal G_Q\!\left(x_tW_{xq}+h_{t-1}W_{hq}\right),
\quad q\in\{z,r\},
\label{eq:integer-z}\\
n_t&=\mathcal C_Q\!\left(x_tW_{xn}+R\!\left( r_t\odot(h_{t-1}W_{hn}) / Q\right)\right),
\label{eq:integer-n}\\
h_t&=\mathcal U_Q\!
\left( (z_t\odot h_{t-1}+(Q-z_t)\odot n_t) / Q \right),
\label{eq:integer-h}
\end{align}
followed by the tied readout $s_t=h_tE^\top$. These elementwise discrete maps are defined for fixed positive rational constants $B_g$ (gate range) and $S$ (candidate step) as
\begin{align}
	\mathcal G_Q(a)&=\clip_{[0,Q]}\!\left(R (a+B_g)Q / 2B_g\right),
	\label{eq:gate-quant}\\
	\mathcal C_Q(a)&=\clip_{[-Q,Q]}\!\bigl(R(a/S)\bigr),\nonumber\\
	\mathcal U_Q(a)&=\clip_{[-Q,Q]}\!\bigl(R(a)\bigr).
	\label{eq:state-quant}
\end{align}

Here, integer arithmetic and clipped rounding simply provide a convenient realization of uniformly spaced discrete maps over $\mathcal S$, rather than numerical approximations to continuous functions. While an unordered symbolic alphabet could in principle encode an equivalent discrete transition, this uniform integer ordering both executes exactly without lookup tables and renders each discrete map monotone, making end-to-end optimization with smooth surrogate gradients straightforward (\cref{sec:training}).

This transition provides three key properties:
\begin{enumerate}[leftmargin=*,nosep]
	\item \emph{Exact endpoints and closure.} Since $\mathcal U_Q(s)=s$ on $\mathcal S$, $z_{t,j}=Q$ preserves $h_{t-1,j}$ bit-for-bit, $z_{t,j}=0$ writes $n_{t,j}$, and $h_t\in\mathcal S^H$ (\cref{app:transition-closure}).
	\item \emph{Decoupled retention.} Applying $r_t$ after $h_{t-1}W_{hn}$ separates memory retention from candidate formation without reconstructing kept coordinates.
	\item \emph{Bitwise--integer $\mathcal O(T)$ execution.} Binary inputs use XNOR--popcount, multi-level states use signed accumulation or $b$ bit planes, and rational scalings use exact integer arithmetic with $\mathcal O(1)$ memory (\cref{app:resources}).
\end{enumerate}
Multi-layer models feed each layer's discrete state directly as the next layer's input.

\subsection{End-to-End Training via Straight-Through Estimation}
\label{sec:training}

\BN{} executes the inference transition exactly on every training forward pass and uses straight-through estimation to propagate surrogate gradients on the backward pass.

At each step, $s_t=h_tE^\top\in\Z^V$ enters a fixed-temperature softmax ($T_{\rm LM}>0$),
\begin{equation}
	p_\theta(\cdot\mid u_{\le t})=\softmax\!\left( h_tE^\top / T_{\rm LM} \right),
	\label{eq:prob-readout}
\end{equation}
to minimize cross-entropy $\mathcal L={-\sum_t\log p_\theta(u_{t+1}\mid u_{\le t})}$.
Softmax normalization is used solely for the training loss and sampling; the entire recurrence and greedy decoding remain strictly integer-valued.

For each discrete operator $q$ with smooth surrogate $\widetilde q$, we apply a straight-through estimator (STE) \citep{bengio2013ste} using the stop-gradient operator $\sg$:
\begin{equation}
	\widehat q(a)
	=\widetilde q(a)+\sg\!\left(q(a)-\widetilde q(a)\right),
	\label{eq:operator-ste}
\end{equation}
so $\widehat q(a)=q(a)$ forward and $\partial\widehat q(a)/\partial a=\partial\widetilde q(a)/\partial a$ backward. Each binary parameter tensor (including $E$ and $h_0$) is backed by a real-valued \emph{latent parameter} tensor $P$ with $q(P)=\operatorname{sign}(P)$, while each discrete operator (binarization, discrete gates and candidates, and rounding) is paired with a smooth monotone surrogate $\widetilde q$ such as sigmoid, $\tanh$, or identity (\cref{app:experimental-protocol}). During backpropagation through time, these surrogate derivatives enter the gate--state products and the recurrent chain rule (\cref{app:transition-details}). After training, the latent parameters are discarded and only $\operatorname{sign}(P)$ is retained.

\section{Experiments}
\label{sec:experiments}

We evaluate \BN{}'s predictive quality per stored bit, arithmetic cost, architectural ablations, and internal finite-state mechanisms. Code is provided at \url{https://github.com/ovo67/BitState_Code}.

\subsection{Experimental Setup}
\label{sec:experimental_setup}

\paragraph{Datasets.}
We train all models from scratch on TinyStories \citep{eldan2023tinystories} and WikiText-103 \citep{merity2017pointer}, using the same dataset-specific tokenizer and token stream across \BN{} and all baselines (\cref{app:experimental-protocol}).

\paragraph{Baselines.}
All baselines, including PTQ source models, are trained from scratch under the same protocol and fall into three groups:
\begin{itemize}[leftmargin=*,nosep]
	\item \textbf{Full-precision (FP32):} a causal Transformer \citep{radford2019language} (GELU, LayerNorm, learned positions, tied embeddings, no dropout), a two-layer GRU \citep{cho2014gru}, a two-layer matrix-state SSM \citep{katharopoulos2020linear,yang2024gated}, and Mamba-3 SISO \citep{lahoti2026mamba3} (exponential-trapezoidal updates, input-dependent rotations, gated MLP, tied embeddings).
	\item \textbf{Quantization-aware training (QAT):} BitNet 1-bit \citep{wang2023bitnet} and BitNet b1.58 \citep{ma2024bitnet} (RoPE, RMSNorm, SwiGLU, 8-bit activations, FP embeddings/heads), MatMul-free LM \citep{zhu2024matmulfree} (HGRNBit MLGRU, SwiGLU, ternary projections/head at 2~bits/weight, 8-bit activations), and Binary Normalized LM \citep{cabral2025binary} (1-bit 0/1 mean-threshold STE transformer with 128 learned positions and a two-layer decoding MLP).
	\item \textbf{Post-training quantization (PTQ):} 16-, 8-, and 4-bit weight-only quantization \citep{nagel2021white} applied without further optimization to separately sized FP32 Transformer source models (FP16 cast for 16-bit; symmetric group-128 weights with FP16 scales for 8-/4-bit).
\end{itemize}

\paragraph{Budgets and evaluation.}
Models train and evaluate on 128-token windows using full-stream validation NLL (nats per target), supplemented by length-1,024 extrapolation (\cref{sec:main-results,app:context-length}). Comparisons span three axes: \emph{parameter storage} (total stored bits including embeddings and scales, counting tied weights once, with widths and depths sized to 8/32/128~Mbit), \emph{training targets} (cumulative next-token targets including repeats: 2/8/32M paired with 8/32/128~Mbit, plus a 32-Mbit sweep over 8/20/40M), and \emph{inference arithmetic cost} (unified 7\,nm full-forward energy \citep{horowitz2014computing,zhang2022pokebnn} over 128 tokens including norms, gating, activations, and online quantization, excluding memory traffic). Protocols and unified energy rules appear in \cref{app:experimental-protocol}.

\begin{figure*}[!t]
\centering
\vspace{-5pt}
\includegraphics[width=0.95\textwidth]{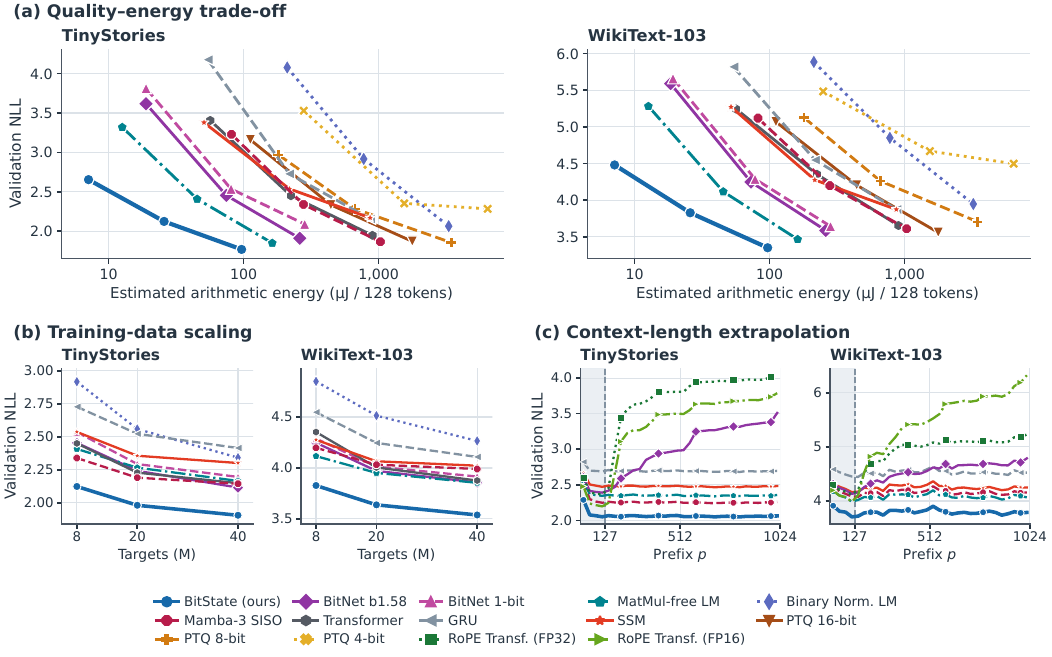}
\caption{\textbf{\BN{} achieves a superior quality--energy trade-off and stable context-length extrapolation.} \textbf{(a)}~Validation NLL versus estimated arithmetic energy across three storage budgets. \textbf{(b)}~NLL versus training targets at a fixed 32-Mbit budget. \textbf{(c)}~NLL remains stable beyond the training context length (shaded), up to 1,024 tokens.}
\label{fig:main-results}
\vspace{-15pt}
\end{figure*}

\subsection{Main Results}
\label{sec:main-results}

\begin{table}[!t]
	\centering
	\footnotesize
	\setlength{\tabcolsep}{2.8pt}
	\renewcommand{\arraystretch}{0.92}
	\caption{\textbf{\BN{} achieves the lowest validation NLL across all matched storage and training budgets.} Column headers denote parameter storage (Mbit) / training targets (M tokens).}
	\vspace{-5pt}
	\label{tab:main-nll}
	\begin{tabular}{@{}lrrrrrr@{}}
		\toprule
		& \multicolumn{3}{c}{TinyStories} & \multicolumn{3}{c}{WikiText-103} \\
		\cmidrule(lr){2-4}\cmidrule(lr){5-7}
		Model & 8/2 & 32/8 & 128/32 & 8/2 & 32/8 & 128/32 \\
		\midrule
		\BN{} & \textbf{2.65} & \textbf{2.12} & \textbf{1.77} & \textbf{4.48} & \textbf{3.83} & \textbf{3.35} \\
		BitNet 1-bit & 3.81 & 2.54 & 2.09 & 5.66 & 4.29 & 3.64 \\
		BitNet b1.58 & 3.62 & 2.45 & 1.91 & 5.59 & 4.25 & 3.59 \\
		MatMul-free LM & 3.32 & 2.41 & 1.85 & 5.28 & 4.12 & 3.47 \\
		Binary Norm.\ LM & 4.08 & 2.92 & 2.06 & 5.89 & 4.85 & 3.95 \\
		Transformer & 3.41 & 2.45 & 1.95 & 5.24 & 4.35 & 3.65 \\
		GRU & 4.18 & 2.73 & 2.16 & 5.82 & 4.55 & 3.87 \\
		SSM & 3.38 & 2.54 & 2.17 & 5.27 & 4.28 & 3.87 \\
		Mamba-3 SISO & 3.23 & 2.34 & 1.87 & 5.12 & 4.20 & 3.61 \\
		PTQ 16-bit & 3.16 & 2.33 & 1.87 & 5.07 & 4.20 & 3.56 \\
		PTQ 8-bit & 2.97 & 2.28 & 1.86 & 5.13 & 4.26 & 3.71 \\
		PTQ 4-bit & 3.53 & 2.35 & 2.28 & 5.48 & 4.67 & 4.50 \\
		\bottomrule
	\end{tabular}
\vspace{-10pt}
\end{table}

\paragraph{Predictive quality per stored bit.}
\BN{} achieves the lowest validation NLL across every storage budget on both TinyStories and WikiText-103 (\cref{tab:main-nll}), outperforming MatMul-free LM ($0.08$--$0.11$ nats at 128~Mbit; $0.28$--$0.80$ at 8--32~Mbit), Mamba-3 SISO ($0.10$--$0.26$ nats at 128~Mbit; $0.22$--$0.64$ at 8--32~Mbit), BitNet b1.58 ($0.14$--$0.24$ nats at 128~Mbit), Binary Normalized LM, and all FP32 and PTQ baselines.

\paragraph{Predictive quality versus arithmetic cost.}
\BN{} also dominates the quality--energy Pareto frontier across all budgets (\cref{fig:main-results}a), reaching strictly lower NLL than MatMul-free LM, BitNet b1.58, Mamba-3 SISO, and Binary Normalized LM with $1.7\times$, $2.6$--$2.9\times$, $11\times$, and $30$--$34\times$ less full-forward energy, while remaining strictly floating-point-free ($0\%$ vs.\ $64$--$100\%$ for baselines).

\paragraph{Training budget at fixed storage.}
\label{sec:training-budget}
Scaling training targets from 8M to 40M at a fixed 32~Mbit improves every architecture along nearly parallel trajectories, and \BN{} maintains a clear, consistent lead over all recurrent, SSM, Transformer, and QAT baselines throughout the sweep (\cref{fig:main-results}b). Because this relative advantage and ordering remain stable across training budgets, we use a single fixed target-to-storage ratio (0.25M targets per Mbit) across our remaining scaling and ablation experiments.

\paragraph{Context-length extrapolation.}
\label{sec:context-length}
Although trained only on 128-token windows, \BN{} extrapolates smoothly to 1,024 tokens with flat validation loss on both datasets (\cref{fig:main-results}c), matching the length stability of full-precision recurrences, Mamba-3 SISO, and MatMul-free LM at substantially lower NLL while RoPE Transformers and BitNet b1.58 degrade sharply beyond $p=127$. Bounded discrete memory thus prevents state drift without positional rescaling.

\subsection{Ablation Studies}
\label{sec:ablations}

We ablate three core axes of \BN{} at 32~Mbit / 8M targets (\cref{app:ablation-protocol}): parameter bit-width, state (activation) bit-width, and gating structure.

\paragraph{Parameter bit-width.}
Varying transition-weight bit-width under a fixed 32-Mbit cap, 1-bit weights outperform ternary, 2-bit, and 3-bit projections on both datasets by unlocking the widest hidden state (\cref{tab:ablation-weights}). Holding width fixed at $H=1440$ explains why: raising weight precision to ternary or 4-bit lowers NLL by under $0.04$ nats while inflating storage by $1.8$--$3.3\times$ (\cref{app:ablation-weights,app:ablation-factorial}). Spending parameter bits on width rather than multi-bit weights thus yields a strictly higher return per bit.

\begin{table}[!b]
    \centering\small
    \setlength{\tabcolsep}{4.5pt}
    \vspace{-5pt}
    \caption{\textbf{Width is more valuable than weight precision under a fixed storage budget.} Binary projections achieve the lowest NLL at matched storage, while higher precision yields only marginal gains at matched width. All variants use 8-bit discrete states and hard gates.}
    \vspace{-5pt}
    \label{tab:ablation-weights}
    \begin{tabular}{@{}lrrrr@{}}
        \toprule
        Weight precision & Width $H$ & Storage & TS & WT \\
        \midrule
        \multicolumn{5}{@{}l}{\textit{Matched storage ($ 32$ Mbit)}} \\
        1-bit (\BN{}) & 1440 & $1.0\times$ & \textbf{2.127} & \textbf{3.828} \\
        Ternary & 1170 / 1167 & $1.0\times$ & 2.154 & 3.866 \\
        2-bit & 1056 & $1.0\times$ & 2.175 & 3.894 \\
        3-bit & 877 / 875 & $1.0\times$ & 2.236 & 3.996 \\
        \addlinespace
        \multicolumn{5}{@{}l}{\textit{Matched width ($H=1440$)}} \\
        1-bit (\BN{}) & 1440 & $1.0\times$ & 2.127 & 3.828 \\
        Ternary & 1440 & $1.8\times$ & 2.103 & 3.800 \\
        4-bit & 1440 & $3.3\times$ & \textbf{2.092} & \textbf{3.789} \\
        \bottomrule
    \end{tabular}
\vspace{-10pt}
\end{table}

\begin{figure}[!ht]
    \centering
    \vspace{-5pt}
    \includegraphics[width=0.94\columnwidth]{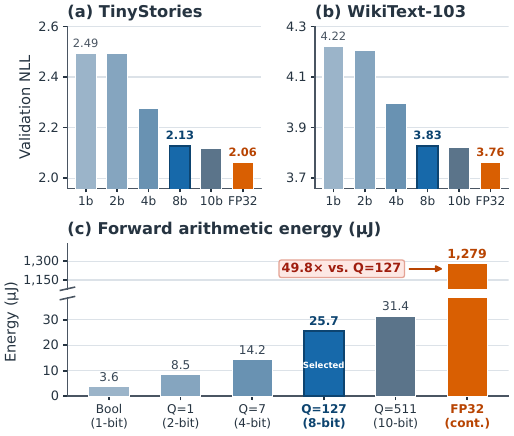}
    \vspace{-3pt}
    \caption{\textbf{Eight-bit discrete states offer a favorable quality--energy trade-off.} \textbf{(a--b)}~Validation NLL improves with state resolution and saturates beyond 8 bits. \textbf{(c)}~Continuous FP32 states and gates yield only marginal further gains at substantially higher arithmetic cost. All variants use 1-bit weights at $H=1440$.}
    \label{fig:ablation-states}
    \vspace{-10pt}
\end{figure}

\paragraph{State and activation bit-width.}
Unlike weights, hidden states act as both memory and activations for projections and readout, directly setting forward arithmetic cost. With 1-bit weights fixed ($H=1440$), expanding states from 1-bit Boolean or 2-bit ($Q=1$) to 8-bit multi-level discrete states ($Q=127$) cuts NLL by $0.36$--$0.39$ nats (\cref{fig:ablation-states}a,b). Beyond 8 bits, discrete-state gains saturate: 10-bit states ($Q=511$) improve NLL by $<0.01$ nats for $22\%$ more energy. Switching to continuous FP32 states, along with continuous activations and gates, yields a further $0.066$-nat reduction, but reintroduces floating-point arithmetic and becomes significantly less efficient, incurring a $49.8\times$ energy jump (\cref{fig:ablation-states}c), a $48$--$51\times$ penalty across 8-, 32-, and 128-Mbit budgets (\cref{app:ablation-transitions}). Eight-bit multi-level discrete states thus offer a far better accuracy--efficiency trade-off while executing purely in byte-level integer arithmetic.

\paragraph{Gating structure.}
We separate gate discretization from gate necessity (\cref{tab:ablation-gates}). Replacing discrete gates with continuous sigmoids leaves NLL nearly unchanged ($-0.005$ TS, $+0.012$ WT) while raising arithmetic energy $1.8\times$ ($25.7\to 46.5\,\mu$J), confirming that discrete gates suffice without floating-point nonlinearities. Conversely, both gates are essential: removing the update gate $z_t$ raises NLL by $0.26$--$0.33$ nats, and reinvesting the freed budget into width ($H=1720/1712$) still degrades NLL by $0.24$--$0.34$ nats. Similarly, removing the reset gate $r_t$ at matched storage degrades NLL by $0.08$--$0.13$ nats (\cref{app:ablation-gating}). Width thus cannot replace explicit keep/write retention and candidate modulation.

\begin{table}[!ht]
    \centering\small
    \setlength{\tabcolsep}{3pt}
    \caption{\textbf{Discrete gates suffice, but selective gating is essential.} Continuous gates offer no consistent improvement, whereas removing either gate degrades predictive quality even when the freed storage is reinvested in width. $\Delta\text{NLL}$ is measured relative to the corresponding full-cell baseline.}
    \vspace{-5pt}
    \label{tab:ablation-gates}
    \begin{tabular}{@{}llrr@{}}
        \toprule
        Gating variant & Width $H$ & TS & WT \\
        \midrule
        Discrete gates (\BN{}, ref.) & 1440 & {2.127} & \textbf{3.828} \\
        \addlinespace
        \multicolumn{4}{@{}l}{\textit{Gate discretization}} \\
        Continuous sigmoid gates & 1440 & $\mathbf{-0.005}$& $+0.012$ \\
        \addlinespace
        \multicolumn{4}{@{}l}{\textit{Gate removal}} \\
        Without update gate & 1440 & $+0.328$ & $+0.258$ \\
        Without update gate (widened) & 1720 / 1712 & $+0.338$ & $+0.239$ \\
        Without reset gate (widened) & 1720 / 1712 & $+0.084$ & $+0.129$ \\
        \bottomrule
    \end{tabular}
\vspace{-10pt}
\end{table}

\subsection{Mechanistic Analysis}
\label{sec:mechanism}

We probe our largest TinyStories model (128~Mbit) from its static 1-bit codebook to sentence-level state composition, distractor retention, and causal interventions (\cref{app:mechanism}).

\begin{figure}[!t]
    \centering
    \vspace{-5pt}
    \includegraphics[width=0.85\columnwidth]{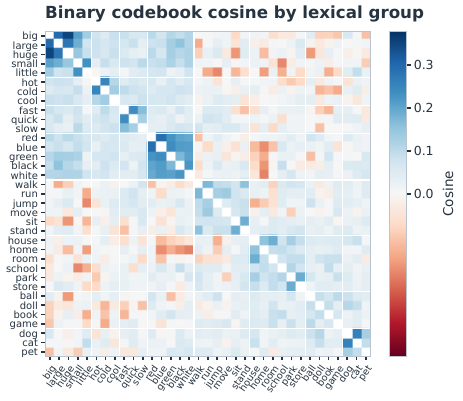}
    \vspace{-10pt}
    \caption{\textbf{Semantic structure emerges in the 1-bit codebook.} Pairwise cosine similarities reveal distinct lexical clusters despite the absence of learned scaling factors or continuous embeddings.}
    \vspace{-10pt}
    \label{fig:mech-codebook}
\end{figure}

\begin{figure*}[!t]
	\centering
	\includegraphics[width=0.91\textwidth]{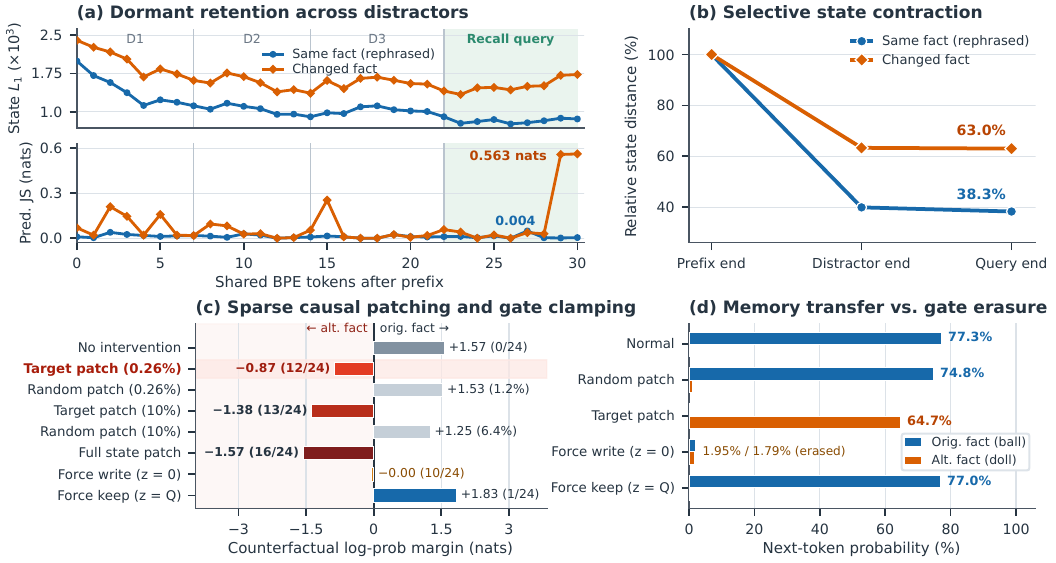}
	\vspace{-7pt}
	\caption{\textbf{Discrete states selectively retain facts in sparse, gate-protected coordinates.}
		\textbf{(a)}~Factual differences persist in the state across distractors while remaining largely dormant in predictions until recall.
		\textbf{(b)}~Paraphrased histories contract more strongly than histories with different facts.
		\textbf{(c)}~Patching only $0.26\%$ of state coordinates per layer reverses the mean prediction margin and flips 12 of 24 initially correct predictions. 
		\textbf{(d)}~In a representative recall example, state patching transfers the recalled fact, while forcing writes or keeps during distractors erases or preserves recall, respectively.}
	\vspace{-10pt}
	\label{fig:mech-main}
\end{figure*}

\paragraph{Lexical structure in the binary codebook.}
Even with bare sign bits and no learned scales, end-to-end training organizes $E$ into clear semantic blocks (\cref{fig:mech-codebook}). Normalized Hamming distance increases monotonically from near-synonyms ($0.381$) and antonyms ($0.420$) to same-category ($0.438$) and cross-category pairs ($0.487$), well below the $0.500$ random baseline (\cref{app:mech-codebook}).

\paragraph{Compositional prefix states.}
To test whether discrete states encode sentence structure rather than merely pooling token codes, we compare anchor sentences (e.g., ``\texttt{Sara gave her friend a gift.}'') against a synonym rewrite (``\texttt{...a present.}''), a single changed fact (``\texttt{...a kiss.}''), a high-overlap hard negative using negation or role reversal (``\texttt{Sara got a gift from her friend.}''), and an unrelated sentence, measuring layer-averaged normalized $L_1$ state distance and next-token JS divergence before and after the period (\cref{tab:mech-prefixes,app:mech-prefixes}). State distance increases monotonically across perturbations; notably, hard negatives share nearly all words with the anchor yet separate farther in state space than changed facts ($3.37$ vs.\ $2.98{\times}10^{-3}$) while driving sharp pre-period prediction divergence ($0.241$ vs.\ $0.042$ nats).

\begin{table}[!ht]
    \centering\footnotesize
    \setlength{\tabcolsep}{4pt}
    \vspace{-5pt}
    \caption{\textbf{Discrete states distinguish semantic changes beyond lexical overlap.} 
    	High-overlap hard negatives induce larger state changes than synonym rewrites or single-fact changes. Entries report mean normalized $L_1$  state distance ($\times 10^3$) and next-token JS divergence (nats) from anchor sentences, before and after the sentence-final period.}
    \vspace{-5pt}
    \label{tab:mech-prefixes}
    \begin{tabular}{@{}lrrrr@{}}
        \toprule
        & \multicolumn{2}{c}{Before period} & \multicolumn{2}{c}{After period} \\
        \cmidrule(lr){2-3}\cmidrule(l){4-5}
        Perturbation & $L_1{\times}10^3$ & JS & $L_1{\times}10^3$ & JS \\
        \midrule
        Synonym & \textbf{2.55} & \textbf{0.034} & \textbf{1.81} & \textbf{0.021} \\
        Changed fact & 2.98 & 0.042 & 2.00 & 0.024 \\
        Hard negative & 3.37 & 0.241 & 2.56 & 0.026 \\
        Unrelated & 5.98 & 0.204 & 4.28 & 0.320 \\
        \bottomrule
    \end{tabular}
\vspace{-10pt}
\end{table}

\paragraph{Selective contraction and dormant retention.}
To probe long-range memory, we construct held-out counterfactual triplets $(A,B,C)$ pairing an anchor ($A$: ``\texttt{Anna had a new ball.}'') with a paraphrase ($B$: ``\texttt{Anna got a new ball.}'') and a changed fact ($C$: ``\texttt{Anna had a new doll.}''), followed by neutral distractor sentences (e.g., ``\texttt{It was a sunny day...}'') and a recall query (``\texttt{Then Anna picked up the new}''; \cref{app:mech-recall}). Across distractors, the recurrence exhibits finite-state predictive equivalence (\cref{fig:mech-main}a,b): paraphrased histories ($A/B$) contract to $38.3\%$ of their post-prefix state distance, whereas changed-fact histories ($A/C$) retain $63.0\%$. This preserved fact remains prediction-dormant during neutral distractors and surfaces only at the recall query ($0.563$ vs.\ $0.004$ nats JS divergence). Coordinate traces (\cref{fig:app-mech-gates}) reveal the gating mechanism: fact-sensitive coordinates open ($z_t=0$) at the informative token (\texttt{ball}/\texttt{doll}) to write the value, then lock ($z_t=Q$) across intervening distractors.

\paragraph{Sparse causal memory and read/write decoupling.}
To test whether these coordinates causally store the recalled fact, we rank coordinates per layer on a separate discovery split by $|h_A-h_C|$ after a distractor and intervene without refitting on held-out pairs (\cref{fig:mech-main}c,d; \cref{app:mech-interventions}). Replacing just the top $k=8$ localized coordinates per layer ($0.26\%$ of $H=3{,}070$) with the counterfactual donor state before recall reverses the original-minus-counterfactual log-probability margin ($+1.57\to-0.87$ nats) and flips half of baseline-correct predictions ($12/24$, approaching the $16/24$ full-patch ceiling, vs.\ $1.2\%$ for random subsets). Clamping the update gate on the top $10\%$ coordinates during the distractor further decouples content from retention (\cref{fig:mech-main}d): on \texttt{ball}/\texttt{doll}, donor patching transfers recall to \texttt{doll} ($64.7\%$), forcing writes ($z_t=0$) overwrites the memory to chance ($1.95\%$ / $1.79\%$), and forcing keeps ($z_t=Q$) preserves \texttt{ball} ($77.0\%$).

Together, these findings form a coherent mechanistic picture: in the wide 1-bit codebook, antonyms and same-category words share most bits to encode common contextual slots ($0.420$--$0.438$ Hamming distance) while relying on focused discriminative dimensions; correspondingly, factual distinctions in the recurrent state localize to sparse coordinates ($0.26\%$ per layer) protected by exact keep/write gating ($z_t\in\{0,Q\}$), explaining why wider states cannot substitute for explicit gating (\cref{sec:ablations}).

\section{Conclusion and Limitations}
\BN{} shows that compact autoregressive language modeling can be learned end to end through finite-state recurrence with strictly 1-bit parameters and bounded multi-level discrete memory, executing its entire forward pass via bitwise logic and exact integer arithmetic without floating-point operations or activation functions. By decoupling parameter precision from state resolution, \BN{} allocates stored bits to wide predictive features while maintaining selective discrete state updates. Across matched storage and training budgets on TinyStories and WikiText-103, it consistently achieves lower validation NLL than full-precision, PTQ, and QAT baselines at substantially lower estimated arithmetic energy, establishing a clear quality--efficiency Pareto frontier alongside stable length extrapolation. Mechanistic analyses further confirm that discrete training organizes the binary codebook semantically and stores task-relevant facts in sparse, gate-protected state coordinates.

Due to limited computational resources, our experiments reach at most 128~Mbit storage (up to 40M training targets); scaling \BN{} to larger model sizes, vocabularies, and training budgets remains future work. Moreover, our efficiency evaluation relies on an analytical 7\,nm arithmetic model while training retains floating-point latent parameters for STE, leaving packed bitwise--integer kernel benchmarking for end-to-end latency and energy to future work.

\section*{Impact Statement}
This paper presents work whose goal is to advance the field of machine learning. There are many potential societal consequences of our work, none of which we feel must be specifically highlighted here.

\bibliography{example_paper}
\bibliographystyle{icml2026}

\newpage
\appendix
\onecolumn

\section{Resource Accounting and Exact Integer Execution}
\label{app:resources}

\subsection{Stored Parameters, State, and Affordable Width}
\label{app:resource-budgets}

For an $L$-layer model, the shared codebook contains $VH$ binary entries, and each layer contains $H$ initial-state entries and six $H\times H$ binary transition matrices, giving \eqref{eq:actual-parameter-bits}. The same codebook serves input lookup and output projection. Dimension headers, fixed rational scales, rounding specifications, and any packing padding belong to deployment overhead. Dense connections are fixed by the architecture, so their indices need not be stored individually.

The persistent state uses $bH$ bits in a coordinatewise representation. Peak working storage also includes gates, candidates, intermediate projections, integer accumulators, and readout buffers. It depends on the evaluation schedule; for example, projections can be fused or evaluated in blocks to reuse temporary buffers. Peak-memory accounting includes these buffers as well as the persistent state.

To make the width comparison precise, let $B$ be the budget available for learned parameters after implementation overhead. For an $L$-layer model whose entries all use $p$ bits, the largest affordable width is
\begin{equation}
	H_p(B)=\left\lfloor
	\frac{\sqrt{(V+L)^2+24LB/p}-(V+L)}{12L}
	\right\rfloor.
	\label{eq:affordable-width}
\end{equation}
This follows by solving $p\bigl(VH+L(6H^2+H)\bigr)\le B$ for $H$. The binary architecture uses $p=1$. When $6LH\ll V+L$ for both models, $H_p\simeq B/\bigl(p(V+L)\bigr)$ and the width ratio is approximately $p$. When $6LH\gg V+L$ for both, $H_p\simeq\sqrt{B/(6Lp)}$ and the ratio is approximately $\sqrt p$. These approximations ignore integer rounding and describe parameter affordability. An expanded width changes persistent state storage ($bH$ bits, with $b=\lceil\log_2(2Q+1)\rceil$) and packed computation according to \eqref{eq:packed-count-proof}.

\subsection{Exact Packed Evaluation of Binary-Weight Projections}
\label{app:packed-evaluation}

For $a,\omega\in\{-1,+1\}^{D}$, their packed bit encodings $\bar a,\bar\omega$ satisfy
\begin{equation}
	a^\top\omega
	=2\,\operatorname{popcount}\!\left(
	\operatorname{XNOR}(\bar a,\bar\omega)\right)-D.
	\label{eq:xnor}
\end{equation}
This is an exact binary inner product~\citep{rastegari2016xnor}. For a length-$H$ projection, let $w$ be the number of bits processed by a packed logical instruction and write $L=\lceil H/w\rceil$. All operations on the final partial word are masked to its valid coordinates. Binary input projections use \eqref{eq:xnor}, requiring one XNOR and population count per word.

For the multi-level discrete configuration, set
$b=\lceil\log_2(2Q+1)\rceil$. Every $a_i\in\{-Q,\ldots,Q\}$
has an exact $b$-bit two's-complement representation
\begin{equation}
	a_i=\sum_{\ell=0}^{b-2}2^\ell\beta_{i\ell}
	-2^{b-1}\beta_{i,b-1},
	\qquad \beta_{i\ell}\in\{0,1\}.
	\label{eq:twos-complement-planes}
\end{equation}
Let $P$ encode the positive entries of $\omega$, and let $B_\ell$
encode the $\ell$th activation plane. The signed plane sum is
\begin{equation}
	d_\ell
	=\sum_{i=1}^{H}\omega_i\beta_{i\ell}
	=\operatorname{popcount}(B_\ell\mathbin{\&}P)
	-\operatorname{popcount}(B_\ell\mathbin{\&}\neg P),
	\label{eq:signed-plane-sum}
\end{equation}
where each population count denotes the sum over all $L$ masked words.
Consequently,
\begin{equation}
	a^\top\omega
	=\sum_{\ell=0}^{b-2}2^\ell d_\ell
	-2^{b-1}d_{b-1}.
	\label{eq:integer-bitplane-dot}
\end{equation}
Equations~\eqref{eq:signed-plane-sum}--\eqref{eq:integer-bitplane-dot}
give an exact implementation using two AND--population-count operations
per plane and word, followed by shifts and signed additions. In particular,
a $0/1$ activation plane is treated as such; it is not substituted into
the bipolar XNOR identity. This construction requires no cached sums of
weight rows and no additional learned coefficients.

There are $3H$ length-$H$ projections of the binary token embedding,
$3H$ projections of the previous discrete state, and $V$ projections of
the updated state for the tied readout. A direct implementation therefore
uses
\begin{equation}
	N_{\rm pc}=\bigl[3H+2b(3H+V)\bigr]L
	\label{eq:popcount-count}
\end{equation}
population counts, together with a comparable number of packed logical
operations and reductions. Plane reconstruction costs
$O(b(3H+V))$ scalar shifts and additions. Converting the state between
coordinate and packed-plane layouts costs at most $O(bH)$ bit operations,
which is included in this term. The elementwise gate and state updates
require $O(H)$ integer arithmetic, rounding, and clipping operations.
Thus an explicit implementation has primitive count
\begin{equation}
	O\!\left(
	[3H+b(3H+V)]\left\lceil\frac{H}{w}\right\rceil
	+b(3H+V)+H
	\right).
	\label{eq:packed-count-proof}
\end{equation}
This expression counts packed logical instructions and sufficiently wide
integer operations; it is not a bound on elapsed time or on one-bit circuit
complexity. The integer widths needed for exactness are specified below.
If an intermediate exceeds the available machine integer width,
its multiword implementation must be included in the execution cost.
Probability normalization and sampling are separate from this count.

The Boolean variant and its resource counts are given in \cref{app:boolean-variant}.

\subsection{Sufficient Integer Widths and Exact Rounded Division}
\label{app:integer-widths}

The following bounds apply to the integer transition in \cref{sec:integer}, with binary matrix entries and $Q\ge1$. For layers above the first, both input and recurrent vectors lie in $[-Q,Q]^H$; replacing $A$ below by $2HQ$ covers their gate and candidate preactivations. The state-product and readout bounds are unchanged. Define
$A=H(Q+1)$. Each input projection has magnitude at most $H$, each
state projection and vocabulary score has magnitude at most $HQ$,
and each gate preactivation has magnitude at most $A$. The reset
product has magnitude at most $HQ^2$; division by $Q$ and nearest-integer
rounding leave magnitude at most $HQ$. The candidate preactivation
therefore also has magnitude at most $A$.

For a single coordinate of the memory update,
\begin{equation}
	\bigl|z h+(Q-z)n\bigr|
	\le z|h|+(Q-z)|n|\le Q^2,
	\qquad 0\le z\le Q.
	\label{eq:state-numerator-bound}
\end{equation}
Each of its two products also has magnitude at most $Q^2$. Thus the
normalized and rounded state remains in $[-Q,Q]$. When evaluating
\eqref{eq:integer-bitplane-dot}, a conservative bound on every partial
sum is $H(2^b-1)$, even though the final dot product is bounded by $HQ$.

Fixed rational scaling constants in the discrete maps may require wider intermediates than
the projections themselves. Write $B_g=u/v$ and $S=c/d$ for fixed
positive integers $u,v,c,d$. The ratios before rounding can be evaluated
exactly as
\begin{equation}
	\frac{(a+B_g)Q}{2B_g}
	=\frac{Q(va+u)}{2u},
	\qquad
	\frac{a}{S}=\frac{da}{c}.
	\label{eq:rational-quantizer-implementation}
\end{equation}
For $|a|\le A$, their numerators have magnitudes at most
$Q(vA+u)$ and $dA$, respectively. For example, the single bound
\begin{equation}
	D_{\max}=\max\left\{
	H(2^b-1),\ A,\ HQ^2,\ Q(vA+u),\ dA,\ 2u,\ c,\ Q
	\right\}
	\label{eq:maximum-integer-intermediate}
\end{equation}
is sufficient for the explicitly described projection, gate, candidate,
and state computations. A signed integer width of
\begin{equation}
	k_{\rm acc}=1+\left\lceil\log_2(D_{\max}+1)\right\rceil
	\label{eq:safe-integer-width}
\end{equation}
can represent all integers in $[-D_{\max},D_{\max}]$.
The scale numerators and denominators are fixed deployment metadata;
their representation and arithmetic widths belong in the resource
accounting.

To evaluate $R(N/D)$ with $D>0$, compute the quotient and remainder of
$|N|$ by $D$, compare the remainder $r$ with $D-r$, and apply the
declared tie rule before restoring the sign. This implements exact
nearest-integer rounding without floating-point arithmetic or an
overflow-prone doubled-remainder comparison. A sign-dependent tie
convention can be applied using the original sign of $N$. Constant
division can use a native integer instruction or an exact specialized
algorithm. It reduces to a shift only for appropriate power-of-two
denominators and rounding semantics; in particular, division by $Q=127$
is not a bit shift.

\subsection{Energy Accounting}
\label{app:energy-accounting}

Fix a hardware implementation and an execution schedule. In an additive resource model, a step costs
\begin{equation}
	\mathcal E_{\rm step}
	=e_{\rm mem}D+\sum_a e_aN_a+\mathcal E_{\rm dec}.
\end{equation}
The quantities $D$ and $N_a$ account for the recurrent core, elementwise state/gate updates, score projection, and layout conversion. Primitive types distinguish logical/counting operations, integer operations at their actual widths, and floating-point or special-function operations when present. The unified full-forward arithmetic energy reported in \cref{fig:main-results}a, \cref{app:full-experimental-results}, and \cref{app:ablation-protocol} isolates the complete arithmetic term $\sum_a e_a N_a$ up to the logit output (excluding memory traffic $e_{\rm mem}D$ and post-logit normalization/sampling $\mathcal{E}_{\rm dec}$ uniformly across all models). Subtracting the costs of two implementations compares their traffic, primitive arithmetic, and decoding contributions. Multiple core memory levels can be handled by replacing $e_{\rm mem}D$ with $\sum_\ell e_\ell D_\ell$. Counts and coefficients include any multiword arithmetic used to realize the stated integer operations.

For $N_{\rm fetch}$ learned coefficients read from a common memory level at matched tensor shapes and access schedules, tightly packed binary storage moves $N_{\rm fetch}$ parameter bits, whereas $p$-bit storage moves $pN_{\rm fetch}$. Cache reuse, word padding, activations, and changes of width determine the full traffic $D$. The additive model gives an energy comparison; actual latency depends on the overlap of computation and memory transfers as well as the throughput of the kernels.

\clearpage

\section{Discrete Transition and Surrogate Details}
\label{app:transition-details}

\subsection{Closure and Exact Keep/Write Paths}
\label{app:transition-closure}

Fix $\theta$, the discrete map constants, and the rounding convention. For each input token, the codebook determines $x_t$. The binary-weight projections, gate maps, and rounding operations then determine $z_t$, $r_t$, and $n_t$ uniquely. The candidate and state-update maps have range $\mathcal S=\{-Q,\ldots,Q\}$, so $h_t\in\mathcal S^H$ whenever $h_{t-1}\in\mathcal S^H$. Induction from the fixed $h_0$ establishes a deterministic trajectory in a state space of size $(2Q+1)^H$.

For each integer $s\in\mathcal S$, nearest-integer rounding returns $s$ and clipping leaves it unchanged. Hence $\mathcal U_Q(s)=s$. Substituting $z_{t,j}=Q$ into \eqref{eq:integer-h} therefore returns $h_{t-1,j}$ exactly, and substituting $z_{t,j}=0$ returns $n_{t,j}$.

\subsection{Boolean-Memory Variant}
\label{app:boolean-variant}
\label{sec:boolean}

The same selective-memory design also admits a Boolean variant with state space $\Hset_{\rm B}=\{0,1\}^H$ and a binary initial state $h_0\in\Hset_{\rm B}$. It retains the binary codebook and transition matrices in \eqref{eq:params} and the input code $x_t=E[u_t]$. Stored bits enter the recurrent projections and readout through the bipolar recoding $\rho(h)=2h-1$. Define the elementwise threshold
\begin{equation}
	\chi(a)=\mathbf1[a>0].
	\label{eq:boolean-special}
\end{equation}
The complete transition is
\begin{align}
	z_t&=\chi\!\left(x_tW_{xz}+\rho(h_{t-1})W_{hz}\right),
	\label{eq:boolean-z}\\
	r_t&=\chi\!\left(x_tW_{xr}+\rho(h_{t-1})W_{hr}\right),
	\label{eq:boolean-r}\\
	n_t&=\chi\!\left(x_tW_{xn}
	+r_t\odot\bigl(\rho(h_{t-1})W_{hn}\bigr)\right),
	\label{eq:boolean-n}\\
	h_t&=z_t\odot h_{t-1}+(1-z_t)\odot n_t\nonumber\\
	&=\mux(z_t,h_{t-1},n_t),
	\label{eq:boolean-h}\\
	s_t&=\rho(h_t)E^\top.
	\label{eq:boolean-s}
\end{align}
All gates and candidates are Boolean. Each update selects either the old bit or the candidate bit, so the recurrence is deterministic and closed on $\Hset_{\rm B}$ without interpolation rounding. This variant changes both the state alphabet and the projection encoding; the main integer model at $Q=1$ has the three-level alphabet $\{-1,0,1\}$.

Boolean memory has $2^H$ nominal states and uses $H$ persistent bits. Learned-parameter storage follows \eqref{eq:actual-parameter-bits}. Since $x_t$ and $\rho(h_t)$ are bipolar, all $(6H+V)$ length-$H$ projections per token use the exact XNOR--population-count identity in \eqref{eq:xnor}. The packed projection cost is $O((6H+V)\lceil H/w\rceil)$, together with gate comparisons and Boolean selection. The probability decoder and STE training follow \cref{sec:training}; the affine recoding $\rho(h)=2h-1$ has derivative 2 during backpropagation.

\subsection{STE Gradient}

Vectorize the latent parameters as $P$, and let $p_t$ be the
next-token probability vector from \eqref{eq:prob-readout}. Let
$J_t^{\rm STE}$ denote the Jacobian of $s_t$ with respect to $P$ obtained
by substituting each surrogate derivative in
\eqref{eq:operator-ste} and applying the chain rule through the recurrent
computation. For a one-hot target vector $e_y$, the update is
\begin{equation}
	\nabla_P^{\rm STE}\mathcal L
	=\sum_t\left(J_t^{\rm STE}\right)^\top
	\frac{p_t-e_{u_{t+1}}}{T_{\rm LM}}.
	\label{eq:ste-gradient}
\end{equation}
The prediction-error vector is computed from the hard automaton's
scores. Each surrogate derivative is evaluated at the inputs
encountered in the hard forward pass, and backpropagation through time
includes dependencies across recurrent steps. This is a prescribed
surrogate update for the discrete operators, not the ordinary derivative
of the piecewise-constant hard parameterization.

\clearpage

\section{Experimental Protocol and Model Configurations}
\label{app:experimental-protocol}

\paragraph{Data and target accounting.}
All reported comparisons reuse a common token stream within each dataset. Training samples length-128 windows and counts 127 next-token targets per window. Exact target counts are listed in \cref{tab:target-budgets}; they count cumulative training tokens, including repeats, rather than distinct tokens. Validation uses the full prepared validation stream at length 128, with 5,712,638 targets for TinyStories and 333,857 for WikiText-103. Reported NLL values are tied to these dataset-specific vocabularies. Model initialization uses seed 1 and random-window sampling uses data seed 1234.

\begin{table}[ht]
	\centering\small
	\caption{Training quotas. Each optimizer step predicts $127B$ targets for batch size $B$. Models within a setting share the same target count.}
	\label{tab:target-budgets}
	\begin{tabular}{rrlrrr}
		\toprule
		Storage (Mbit) & Targets & Model group & Batch & Steps & Exact targets \\
		\midrule
		8 & 2M & All & 8 & 1,968 & 1,999,488 \\
		32 & 8M & All & 8 & 7,874 & 7,999,984 \\
		32 & 20M & \BN{}, MatMul-free, Mamba-3, Bin.\ Norm. & 8 & 19,680 & 19,994,880 \\
		32 & 20M & Transformer, BitNet, GRU, SSM, PTQ & 16 & 9,840 & 19,994,880 \\
		32 & 40M & \BN{}, MatMul-free, Mamba-3, Bin.\ Norm. & 8 & 39,370 & 39,999,920 \\
		32 & 40M & Transformer, BitNet, GRU, SSM, PTQ & 16 & 19,685 & 39,999,920 \\
		128 & 32M & All & 8 & 31,496 & 31,999,936 \\
		\bottomrule
	\end{tabular}
\end{table}

\paragraph{Parameter storage.}
The experimental GRUs use a tied vocabulary codebook, six transition matrices per layer, and a learned binary initial state per layer, giving binary parameter storage $P_{\rm bits}=VH+L(6H^2+H)$ as in \eqref{eq:actual-parameter-bits} (\cref{app:resource-budgets}). State precision is counted separately from parameters. The recurrent state takes integer values in $\{-127,\ldots,127\}$. Reported byte-state and packed-parameter counts reflect the deployment storage layout, while reference PyTorch evaluation executes the exact integer transition using Boolean and int32 tensors.

For BitNet, reported storage includes low-bit projection weights, floating-point embeddings and output heads, and scaling parameters. For BitNet b1.58, ternary weights are accounted for at 1.58 bits per weight in the 8-Mbit setting and $\log_2 3$ bits per weight in the 32- and 128-Mbit settings; floating-point tensors are counted at FP16 precision. Both represent idealized coding costs, and QAT validation is evaluated prior to an FP16 storage round trip of the floating-point tensors. PTQ storage instead counts the packed payload including group scales and padding, using symmetric weight-only quantization with group size 128 for 8- and 4-bit models (with 1-bit PTQ at 8~Mbit included in \cref{app:full-experimental-results} as an extreme-compression reference).

For the four-block baselines (\cref{tab:baseline-configs}), MatMul-free LM counts 2~bits per ternary projection and untied vocabulary-head weight ($n(4d^2+3dm)+Vd$ entries) plus 16~bits (FP16) per input-embedding entry, RMSNorm weight, forget lower bound, and per-matrix scale ($Vd+n(9d+m)+2d+6n+1$ entries, where $n=4$, $d$ is model width, $m$ is FFN width, and $V$ is vocabulary size); Mamba-3 SISO counts 32~bits (FP32) for every independent parameter with tied input/output embeddings ($Vd+d+n(Id+2d^2+3dm+2d+2K+2HK+2H)$ parameters, where $H=2d/16$ is the number of SISO value heads, $K=128$ is state dimension, and $I=4d+2K+3H+K/4$); and Binary Normalized LM counts 1~bit per independent parameter across the token embedding, $C=128$ learned position table, causal attention and $2d$-wide FFN projections and biases, two-layer decoding MLP (widths $a,b$), and untied vocabulary head ($(V+C)d+2d+n(8d^2+7d)+da+ab+bV+a+b+V$ bits).

\paragraph{Tokenization and vocabulary construction.}
We start from GPT-2's byte-level BPE tokenizer \citep{radford2019language} and construct a compact vocabulary capped at 5,000 tokens to limit the parameters allocated to embeddings under tight storage budgets. Vocabulary pruning is performed exclusively on the training split of each dataset: we prune unused token types while retaining all merge dependencies of observed tokens, all byte symbols, and EOS, preserving segmentation on the training split and lossless UTF-8 coverage. Retained merges keep their original order, and token IDs are reassigned contiguously with EOS last. The resulting vocabularies contain 4,842 tokens for TinyStories and 4,932 for WikiText-103. The prepared training/validation streams contain 567,386,686/5,712,639 tokens for TinyStories and 157,892,577/333,858 for WikiText-103, including EOS. Within each dataset, all models share the same tokenizer, splits, and token streams under a common preprocessing protocol.

\paragraph{Baseline architectures and quantization.}
All baselines, including PTQ source models, are trained from scratch on the same dataset-specific training stream and organized into three groups:
\begin{itemize}[leftmargin=*,nosep]
	\item \textbf{Float (full precision).} Parameters and arithmetic use FP32 by default, including PTQ source training and dequantized reference evaluation: (i)~\emph{Transformer} \citep{radford2019language}, a causal Transformer with GELU, LayerNorm, learned positional embeddings, tied input/output embeddings, and no dropout; (ii)~\emph{GRU} \citep{cho2014gru}, a two-layer reset-after GRU with sigmoid gates, tanh candidates, zero initial states, tied embeddings, standard biases, and no dropout or additional normalization; (iii)~\emph{SSM}, a custom matrix-state control related to linear attention \citep{katharopoulos2020linear,yang2024gated} with two residual pre-LayerNorm layers, four heads, key dimension 16, per-head updates $M_t=f_tM_{t-1}+(1-f_t)k_tv_t^\top$, query-based reads, and a tied vocabulary head; and (iv)~\emph{Mamba-3 SISO} \citep{lahoti2026mamba3}, a four-block single-input single-output state-space model with RMSNorm, exponential-trapezoidal state updates, input-dependent rotations over half the $K=128$ state dimensions, shared normalized $B$/$C$, SSM expansion factor 2 with value-head width 16, gated MLP, and tied embeddings (evaluated in the equivalent PyTorch window form).
	\item \textbf{Quantization-aware training (QAT).} \emph{BitNet 1-bit} \citep{wang2023bitnet} and \emph{BitNet b1.58} \citep{ma2024bitnet} use RoPE, RMSNorm, SwiGLU, per-token symmetric 8-bit activation quantization in BitLinear layers, and floating-point token embeddings and vocabulary output heads (\emph{BitNet 1-bit} uses binary attention/FFN projection weights, whereas \emph{BitNet b1.58} uses ternary projection weights in $\{-1,0,1\}$ with a per-matrix absolute-mean scale: 1.58 bits/weight at 8~Mbit and $\log_2 3$ bits/weight at 32 and 128~Mbit). \emph{MatMul-free LM} \citep{zhu2024matmulfree} uses four HGRNBit MLGRU blocks with per-layer forget lower bounds, RMSNorm, SwiGLU, and an untied ternary vocabulary head; BitLinear layers use absmean ternary weights (2~bits/weight) and per-token symmetric 8-bit activation quantization. \emph{Binary Normalized LM} \citep{cabral2025binary} applies 0/1 mean-threshold STE binarization to token and 128-position embeddings, projections, biases, a two-layer GELU decoding MLP, and an untied vocabulary head across four causal attention blocks (head dimension 32, FFN width $2d$, affine-free normalization).
	\item \textbf{Post-training quantization (PTQ).} We compress FP32 Transformer source models \citep{radford2019language,nagel2021white} after they complete the matched training quota without further optimization, training a separate source architecture sized for each target compressed budget: \emph{PTQ 16-bit} casts matrix weights and floating-point vectors to FP16; \emph{PTQ 8-bit} applies symmetric uniform weight-only quantization to all matrices (including the tied embedding) in groups of 128 weights along each matrix's last dimension, with an FP16 absolute-maximum scale per group and FP16 small vectors; and \emph{PTQ 4-bit} applies the same groupwise scheme with 4-bit weight codes while retaining the group size and FP16 scale/vector storage of PTQ 8-bit.
\end{itemize}

\paragraph{Model architectures and training hyperparameters.}
\Cref{tab:integer-configs} summarizes the \BN{} architectures and surrogate hyperparameters. All use two layers, $Q=127$, a $\tanh(P/\tau)$ latent-parameter surrogate, and code/weight/initial-state latent-parameter temperatures $\tau$ of 0.12/0.18/0.12. Gate, candidate, and state surrogates are sigmoid, tanh, and identity, respectively. The candidate and gate surrogate temperatures are denoted $A$ and $G$, and the probability decoder temperature is $T_{\rm LM}$. A nonzero clipping ratio $k$ projects each latent parameter to $[-k\tau,k\tau]$; zero denotes no such projection. Discrete state-map constants and training surrogate temperatures are distinct hyperparameters.

\begin{table}[htbp]
	\centering\footnotesize
	\setlength{\tabcolsep}{4pt}
	\caption{\BN{} architectures and surrogate hyperparameters. All models use AdamW with $\beta=(0.9,0.999)$, gradient clipping at 5, and cosine learning-rate decay without warmup; weight decay (WD) is listed per setting.}
	\label{tab:integer-configs}
	\begin{tabular}{llrrrrrrrr}
		\toprule
		Dataset & Mbit / targets & $H$ & $S$ & $B_g$ & $A$ & $G$ & $T_{\rm LM}$ & $k$ & WD \\
		\midrule
		TinyStories & 8 / 2M & 639 & 46 & 85 & 4956.66 & 55.099 & 37.265 & 0 & 0.1 \\
		 & 32 / 8M & 1443 & 69 & 128 & 7448.55 & 82.800 & 56.000 & 0 & 0.1 \\
		 & 32 / 20M & 1443 & 69 & 128 & 7448.55 & 82.800 & 56.000 & 0 & 0.04 \\
		 & 32 / 40M & 1443 & 69 & 128 & 7448.55 & 82.800 & 56.000 & 0 & 0.02 \\
		 & 128 / 32M & 3070 & 101 & 192 & 10902.95 & 96.000 & 93.333 & 3 & 0.025 \\
		\midrule
		WikiText-103 & 8 / 2M & 636 & 46 & 85 & 4945.01 & 54.970 & 37.178 & 0 & 0.1 \\
		 & 32 / 8M & 1440 & 69 & 128 & 7440.80 & 82.714 & 55.942 & 0 & 0.1 \\
		 & 32 / 20M & 1440 & 69 & 128 & 7440.80 & 82.714 & 55.942 & 0 & 0.04 \\
		 & 32 / 40M & 1440 & 69 & 128 & 7440.80 & 82.714 & 55.942 & 0 & 0.02 \\
		 & 128 / 32M & 3066 & 101 & 192 & 10868.67 & 120.693 & 81.713 & 0 & 0.025 \\
		\bottomrule
	\end{tabular}
\end{table}

The \BN{} models in \cref{tab:integer-configs} start at learning rate 0.006 and follow a cosine schedule without warmup to $0.006\cdot2^{-16}=9.16\times10^{-8}$. At 32~Mbit with 20M and 40M targets, \BN{}, MatMul-free LM, Mamba-3 SISO, and Binary Normalized LM use batch size 8 (19,680 and 39,370 optimizer steps, respectively), whereas the other baselines use batch size 16 for the same total target counts (\cref{tab:target-budgets}). We train \BN{} without dropout and keep discrete map constants and surrogate temperatures fixed throughout training.

\Cref{tab:baseline-configs} lists the architecture dimensions and peak learning rates for all baselines across 8, 32, and 128~Mbit. The standard FP32 baselines (Transformer, GRU, SSM), BitNet models, and PTQ source Transformers use AdamW ($\beta=(0.9,0.95)$, gradient clipping at 1), a 1\% linear warmup, and cosine decay to $0.1\times$ peak LR with weight decay 0.1, except the 128-Mbit BitNet models which use a cosine floor of $0.5\times$ peak LR and set weight decay to 0 in the second half of training. Ternary \BN{} uses AdamW ($\beta=(0.9,0.999)$, weight decay 0.02, gradient clipping at 5), peak LR 0.006 without warmup, and step decay (halving every 1,000, 4,000, and 8,000 steps at 8, 32, and 128~Mbit, respectively).

MatMul-free LM, Mamba-3 SISO, and Binary Normalized LM (\cref{tab:baseline-configs}) use BF16 autocast with FP32 master weights, seeds 1/1234/4321, batch 8 across all five settings, AdamW ($\beta=(0.9,0.95)$, $\varepsilon=10^{-8}$, gradient clipping at 1), 1\% linear warmup from $0.01\times$ peak LR, cosine decay to $0.1\times$ peak LR, and weight decay 0.1 on $\ge 2$D parameters (0 for Binary Normalized LM).

\paragraph{Unified full-forward arithmetic energy accounting.}
To compare all architectures on an identical operator scope, we evaluate the arithmetic term $\sum_a e_a N_a$ for a batch-one, $T=128$-token forward pass producing all $V$ logits at every position. Every model includes (i)~its core linear projections, sequence mixing (causal attention, matrix/trapezoidal SSM, or recurrent cell), and vocabulary readout under its idealized native precision assuming offline pre-quantized weights, and (ii)~all runtime elementwise activations, normalizations, gating, residual additions, causal attention softmax, and online per-token activation quantization/rescaling. Memory traffic, packing/indexing overhead, and post-logit sampling softmax are excluded uniformly across all models.

We adopt consistent 7\,nm unit energies (\cref{tab:energy-units}) scaled from \citet{horowitz2014computing,zhang2022pokebnn,wang2023bitnet}: 1-bit addition $0.000875$\,pJ ($=\mathrm{INT8\ ADD}/8$), integer additions linear in bit width ($0.007$/$0.014$/$0.028$\,pJ for 8/16/32-bit), integer multiplications ($0.07$/$0.28$/$1.09$\,pJ for 8/16/32-bit), FP16 arithmetic ($0.16$/$0.34$\,pJ), FP32 arithmetic ($0.38$/$1.31$\,pJ), and $13.52$\,pJ ($=8\times$FP32 MAC) per FP32 transcendental or variable division ($\exp$, $\mathrm{div}$, $\mathrm{rsqrt}$). Under optimal per-token reciprocal hoisting, each normalization incurs $3D$ FP32 multiplications, $1D$ (RMSNorm) or $3D$ (LayerNorm) FP32 additions, and one $\mathrm{rsqrt}$; each online symmetric INT8 activation quantization/rescaling uses one reciprocal per token plus elementwise FP32 scaling, comparison, and rounding.
\begin{itemize}[leftmargin=*,nosep]
	\item \emph{\BN{} and discrete recurrent variants:} Core XNOR/bit-plane reductions (\cref{app:ablation-energy}) plus exact-bit-width integer elementwise transitions totaling $5.585$\,pJ per $(t,l,j)$ coordinate for $Q=127$ ($4$ Barrett 32-bit constant divisions, $2$ INT16 reset/state products/divisions, $2$ INT8 interpolation products, $17$ INT32 adds, $2$ INT16 adds, $3$ INT8 adds; $0.169$\,pJ for Boolean threshold/mux), requiring \textbf{zero floating-point operations}.
	\item \emph{BitNet and MatMul-free LM:} BitNet uses idealized INT8 projection additions, FP16 attention, and FP16 readout, plus FP32 RMSNorm, online activation quantization/rescaling, SwiGLU, residuals, and causal softmax. Because MatMul-free LM implements ternary weights as 2-bit projections without custom unstructured zero-skipping hardware \citep{zhu2024matmulfree}, its 25 BitLinear projections (including the untied ternary head) are priced as 2-bit integer bit-plane additions ($2\times 0.007=0.014$\,pJ per reduction) alongside its 38 RMSNorms, 25 online activation quantizers/rescalers, FP32 MLGRU recurrence/gating, and SwiGLU. (Even under two optimistic sensitivity relaxations---pricing dense ternary projections at 1~INT8 addition/subtraction and lowering $\exp$/$\mathrm{div}$/$\mathrm{rsqrt}$ to $4.0$\,pJ---MatMul-free LM still requires $7.56$/$25.95$/$90.40\,\mu$J on TinyStories with $67$--$92\%$ floating-point arithmetic. Under these optimistic assumptions, MatMul-free LM approaches or slightly undercuts \BN{}'s estimated arithmetic cost, but retains higher validation NLL and substantial floating-point computation. Thus, strict matched-budget energy dominance depends on the hardware cost assumptions, whereas \BN{}'s favorable quality--cost trade-off and floating-point-free forward computation remain.)
	\item \emph{FP32, Mamba-3 SISO, Binary Normalized LM, and PTQ:} FP32 Transformer, GRU, SSM, and Mamba-3 SISO include all core FP32 operations plus LayerNorm/RMSNorm, causal softmax, and nonlinear activations ($\mathrm{GELU}$, $\mathrm{SiLU}$, $\sigma$, $\tanh$). Binary Normalized LM counts sparse 0/1 FP32 row additions, FP32 causal attention, LayerNorm, GELU, softmax, and residuals. Weight-only PTQ models are evaluated under dequantized FP32 execution; even if PTQ 16-bit is instead evaluated with native FP16 arithmetic ($0.34$/$0.16$\,pJ), its 128-Mbit TinyStories cost remains $545.2\,\mu$J ($5.6\times$ \BN{}).
\end{itemize}

\begin{table}[htbp]
	\centering\small
	\setlength{\tabcolsep}{7pt}
	\caption{Unified 7\,nm unit arithmetic energies (pJ per primitive operation).}
	\label{tab:energy-units}
	\begin{tabular}{lr|lr}
		\toprule
		Operation & pJ & Operation & pJ \\
		\midrule
		1-bit ADD ($\text{INT8}/8$) & 0.000875 & INT8 / INT16 / INT32 MUL & 0.07 / 0.28 / 1.09 \\
		INT8 / INT16 / INT32 ADD & 0.007 / 0.014 / 0.028 & FP16 ADD / MUL & 0.16 / 0.34 \\
		FP32 ADD / MUL & 0.38 / 1.31 & FP32 $\exp$, $\mathrm{div}$, $\mathrm{rsqrt}$ & 13.52 \\
		\bottomrule
	\end{tabular}
\end{table}

\begin{table}[htbp]
	\centering\footnotesize
	\setlength{\tabcolsep}{4pt}
	\caption{Baseline model dimensions and peak learning rates across storage budgets (TS / WT). Within each architecture, the 32-Mbit 8M-, 20M-, and 40M-target settings share the same 32-Mbit shape (except $^*$BitNet 1-bit on TinyStories, which uses FFN width 1616 at 20M and 40M targets).}
	\label{tab:baseline-configs}
	\begin{tabular}{lrrrrrr}
		\toprule
		Model & Mbit & $L$ & Width $d$ (TS / WT) & Heads / MLP & FFN $m$ (TS / WT) & Peak LR \\
		\midrule
		\multicolumn{7}{@{}l}{\textit{Float (full precision)}} \\
		Transformer & 8 & 2 & 41 / 41 & 1 & 192 / 170 & 0.003 \\
		 & 32 & 2 & 125 / 125 & 5 & 500 / 478 & 0.003 \\
		 & 128 & 4 & 240 / 240 & 6 & 975 / 964 & 0.002 \\
		GRU & 8 & 2 & 46 / 45 & --- & --- & 0.003 \\
		 & 32 & 2 & 150 / 148 & --- & --- & 0.003 \\
		 & 128 & 2 & 409 / 407 & --- & --- & 0.002 \\
		SSM & 8 & 2 & 44 / 44 & 4 & --- & 0.003 \\
		 & 32 & 2 & 172 / 168 & 4 & --- & 0.003 \\
		 & 128 & 2 & 544 / 540 & 4 & --- & 0.002 \\
		Mamba-3 SISO & 8 & 4 & 32 / 32 & 4 val. & 56 / 56 & 0.003 \\
		 & 32 & 4 & 88 / 88 & 11 val. & 176 / 176 & 0.003 \\
		 & 128 & 4 & 224 / 224 & 28 val. & 448 / 448 & 0.003 \\
		\addlinespace
		\multicolumn{7}{@{}l}{\textit{Quantization-aware training (QAT)}} \\
		BitNet 1-bit & 8 & 2 & 50 / 50 & 1 & 232 / 232 & 0.0006 \\
		 & 32 & 2 & 192 / 192 & 6 & 1520$^*$ / 1136 & 0.0006 \\
		 & 128 & 2 & 704 / 704 & 11 & 3408 / 2992 & 0.0003 \\
		BitNet b1.58 & 8 & 2 & 50 / 48 & 1 & 232 / 224 & 0.0006 \\
		 & 32 & 2 & 192 / 192 & 6 & 936 / 640 & 0.0006 \\
		 & 128 & 2 & 672 / 672 & 12 & 2800 / 2496 & 0.0003 \\
		MatMul-free LM & 8 & 4 & 80 / 80 & MLGRU & 216 / 216 & 0.0006 \\
		 & 32 & 4 & 272 / 272 & MLGRU & 728 / 728 & 0.0006 \\
		 & 128 & 4 & 784 / 776 & MLGRU & 2088 / 2072 & 0.0006 \\
		Binary Norm.\ LM & 8 & 4 & 256 / 256 & 8; $1376{\to}672$ & 512 / 512 & 0.0001 \\
		 & 32 & 4 & 608 / 608 & 19; $3232{\to}1632$ & 1216 / 1216 & 0.0001 \\
		 & 128 & 4 & 1408 / 1408 & 44; $7520{\to}3744$ & 2816 / 2816 & 0.0001 \\
		\addlinespace
		\multicolumn{7}{@{}l}{\textit{Post-training quantization (PTQ source Transformers)}} \\
		PTQ 16-bit & 8 & 2 & 72 / 72 & 1 & 336 / 304 & 0.00357 \\
		 & 32 & 2 & 208 / 208 & 4 & 736 / 704 & 0.00252 \\
		 & 128 & 4 & 352 / 352 & 8 & 1504 / 1488 & 0.00178 \\
		PTQ 8-bit & 8 & 2 & 104 / 104 & 2 & 480 / 448 & 0.00317 \\
		 & 32 & 2 & 272 / 272 & 4 & 992 / 944 & 0.00227 \\
		 & 128 & 4 & 512 / 512 & 8 & 2176 / 2176 & 0.00151 \\
		PTQ 4-bit & 8 & 2 & 152 / 136 & 2 & 512 / 512 & 0.00283 / 0.00292 \\
		 & 32 & 2 & 448 / 448 & 7 & 1792 / 1744 & 0.00184 \\
		 & 128 & 4 & 704 / 704 & 11 & 3168 / 3152 & 0.00129 \\
		PTQ 1-bit & 8 & 2 & 424 / 424 & 8 & 1536 / 1488 & 0.00190 \\
		\addlinespace
		\multicolumn{7}{@{}l}{\textit{Discrete recurrent variant}} \\
		Ternary \BN{} & 8 & 2 & 533 / 531 & --- & --- & 0.006 \\
		 & 32 & 2 & 1175 / --- & --- & --- & 0.006 \\
		 & 128 & 2 & 2469 / --- & --- & --- & 0.006 \\
		\bottomrule
	\end{tabular}
\end{table}

\paragraph{Selection and scope.}
Within each architecture and resource budget, configurations are selected according to validation NLL at the end of the prescribed training quota under matched parameter-bit and training-target budgets.

\clearpage

\section{Complete Result Tables}
\label{app:full-experimental-results}

The benchmark tables cover the three main storage budgets and two additional 32-Mbit training quotas. Each NLL and its corresponding energy estimate use the same model configuration. Bold marks the lowest NLL in each column. Ternary \BN{} uses ideal storage coding. Dashes denote settings not evaluated. Energy estimates use the unified 7\,nm full-forward arithmetic model (\cref{app:experimental-protocol}), covering core projections, attention/recurrence, readout, and all runtime activations, normalizations, gating, and online activation quantization/rescaling for a batch-one, 128-token all-logit pass. \BN{} achieves the lowest NLL among the tabulated models in nine of the ten comparisons. On TinyStories at 32 Mbit / 40M targets, PTQ 4-bit reaches 1.9044 versus 1.9060 for \BN{} (at $60\times$ higher arithmetic energy). Note that PTQ baselines are excluded from the main-text training-budget sweep (\cref{fig:main-results}b) because their FP32 source models possess substantially more parameter capacity during training before post-hoc compression, giving them an inherent advantage when absorbing larger training budgets. \Cref{tab:energy-breakdown-128m} further decomposes 128-Mbit arithmetic energy into core projections/mixing versus runtime activation and normalization overhead alongside each model's floating-point share.

\begin{figure}[ht]
	\centering
	\includegraphics[width=0.82\textwidth]{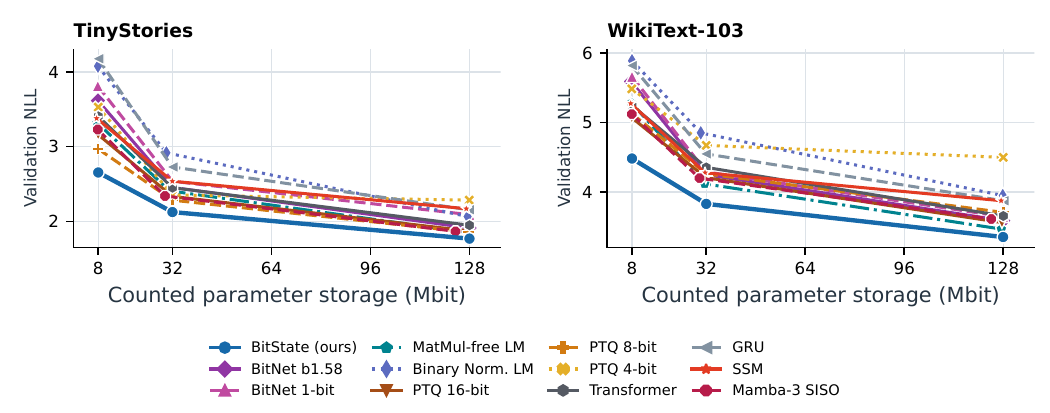}
	\caption{Validation NLL versus parameter storage under the fixed 32:8
		storage/target ratio. Lines connect evaluated configurations of each
		model family at 8/32/128 Mbit and 2/8/32M targets. PTQ sizes refer to
		compressed deployment payloads.}
	\label{fig:parameter-storage}
\end{figure}

\begin{table}[htbp]
	\centering\small
	\setlength{\tabcolsep}{5pt}
	\caption{TinyStories validation NLL (nats per target). Headers give Mbit / millions of training targets. Dashes denote settings not evaluated.}
	\label{tab:full-tinystories-nll}
	\begin{tabular}{lrrrrr}
		\toprule
		Model & 8 / 2 & 32 / 8 & 32 / 20 & 32 / 40 & 128 / 32 \\
		\midrule
		\BN{} & \textbf{2.6543} & \textbf{2.1241} & \textbf{1.9817} & 1.9060 & \textbf{1.7689} \\
		BitNet 1-bit & 3.8121 & 2.5361 & 2.2940 & 2.1963 & 2.0896 \\
		BitNet b1.58 & 3.6162 & 2.4544 & 2.2429 & 2.1159 & 1.9104 \\
		MatMul-free LM & 3.3191 & 2.4083 & 2.2666 & 2.1662 & 1.8494 \\
		Binary Normalized LM & 4.0771 & 2.9174 & 2.5592 & 2.3423 & 2.0641 \\
		Transformer & 3.4055 & 2.4505 & 2.2289 & 2.1491 & 1.9478 \\
		GRU & 4.1760 & 2.7277 & 2.5230 & 2.4153 & 2.1554 \\
		SSM & 3.3784 & 2.5372 & 2.3569 & 2.3018 & 2.1693 \\
		Mamba-3 SISO & 3.2296 & 2.3395 & 2.1907 & 2.1448 & 1.8663 \\
		PTQ 16-bit & 3.1607 & 2.3336 & 2.0949 & 1.9955 & 1.8708 \\
		PTQ 8-bit & 2.9700 & 2.2833 & 2.0396 & 1.9360 & 1.8553 \\
		PTQ 4-bit & 3.5287 & 2.3532 & 2.0016 & \textbf{1.9044} & 2.2838 \\
		PTQ 1-bit & 8.4776 & --- & --- & --- & --- \\
		Ternary \BN{} & 2.7358 & 2.2100 & --- & --- & 1.7979 \\
		\bottomrule
	\end{tabular}
\end{table}

\begin{table}[htbp]
	\centering\small
	\setlength{\tabcolsep}{5pt}
	\caption{TinyStories unified full-forward arithmetic energy ($\mu$J per 128-token all-logit pass). Headers give Mbit / millions of training targets. Energy estimates correspond to the evaluated configurations in \cref{tab:full-tinystories-nll} under the unified protocol of \cref{app:experimental-protocol}; dashes denote settings not evaluated.}
	\label{tab:full-tinystories-energy-uJ}
	\begin{tabular}{lrrrrr}
		\toprule
		Model & 8 / 2 & 32 / 8 & 32 / 20 & 32 / 40 & 128 / 32 \\
		\midrule
		\BN{} & 7.106 & 25.798 & 25.798 & 25.798 & 96.847 \\
		BitNet 1-bit & 18.977 & 80.891 & 81.852 & 81.852 & 284.219 \\
		BitNet b1.58 & 18.951 & 74.647 & 74.634 & 74.621 & 260.915 \\
		MatMul-free LM & 12.628 & 45.363 & 45.363 & 45.363 & 163.464 \\
		Binary Normalized LM & 210.952 & 777.963 & 808.838 & 830.925 & 3318.273 \\
		Transformer & 56.703 & 224.632 & 224.632 & 224.632 & 902.897 \\
		GRU & 54.454 & 218.594 & 218.594 & 218.594 & 871.419 \\
		SSM & 51.001 & 218.987 & 218.987 & 218.987 & 868.139 \\
		Mamba-3 SISO & 81.472 & 278.476 & 278.476 & 278.476 & 1034.628 \\
		PTQ 16-bit & 112.379 & 444.365 & 444.365 & 444.365 & 1783.874 \\
		PTQ 8-bit & 181.247 & 671.467 & 671.467 & 671.467 & 3471.698 \\
		PTQ 4-bit & 280.017 & 1554.093 & 1554.093 & 1554.093 & 6453.017 \\
		PTQ 1-bit & 1358.316 & --- & --- & --- & --- \\
		Ternary \BN{} & 4.816 & 15.702 & --- & --- & 50.438 \\
		\bottomrule
	\end{tabular}
\end{table}

\begin{table}[htbp]
	\centering\small
	\setlength{\tabcolsep}{5pt}
	\caption{WikiText-103 validation NLL (nats per target). Headers give Mbit / millions of training targets. Dashes denote settings not evaluated.}
	\label{tab:full-wikitext103-nll}
	\begin{tabular}{lrrrrr}
		\toprule
		Model & 8 / 2 & 32 / 8 & 32 / 20 & 32 / 40 & 128 / 32 \\
		\midrule
		\BN{} & \textbf{4.4805} & \textbf{3.8280} & \textbf{3.6380} & \textbf{3.5386} & \textbf{3.3508} \\
		BitNet 1-bit & 5.6608 & 4.2882 & 4.0128 & 3.9160 & 3.6439 \\
		BitNet b1.58 & 5.5897 & 4.2475 & 3.9716 & 3.8575 & 3.5865 \\
		MatMul-free LM & 5.2817 & 4.1165 & 3.9518 & 3.8544 & 3.4655 \\
		Binary Normalized LM & 5.8870 & 4.8503 & 4.5140 & 4.2657 & 3.9473 \\
		Transformer & 5.2440 & 4.3530 & 4.0051 & 3.8768 & 3.6537 \\
		GRU & 5.8187 & 4.5473 & 4.2462 & 4.1082 & 3.8730 \\
		SSM & 5.2727 & 4.2762 & 4.0659 & 4.0224 & 3.8735 \\
		Mamba-3 SISO & 5.1197 & 4.1978 & 4.0325 & 3.9903 & 3.6096 \\
		PTQ 16-bit & 5.0689 & 4.2048 & 3.7896 & 3.6650 & 3.5587 \\
		PTQ 8-bit & 5.1263 & 4.2601 & 3.7125 & 3.5772 & 3.7054 \\
		PTQ 4-bit & 5.4839 & 4.6694 & 3.7549 & 3.5779 & 4.4974 \\
		PTQ 1-bit & 9.2935 & --- & --- & --- & --- \\
		Ternary \BN{} & 4.5471 & --- & --- & --- & --- \\
		\bottomrule
	\end{tabular}
\end{table}

\begin{table}[htbp]
	\centering\small
	\setlength{\tabcolsep}{5pt}
	\caption{WikiText-103 unified full-forward arithmetic energy ($\mu$J per 128-token all-logit pass). Headers give Mbit / millions of training targets. Energy estimates correspond to the evaluated configurations in \cref{tab:full-wikitext103-nll} under the unified protocol of \cref{app:experimental-protocol}; dashes denote settings not evaluated.}
	\label{tab:full-wikitext103-energy-uJ}
	\begin{tabular}{lrrrrr}
		\toprule
		Model & 8 / 2 & 32 / 8 & 32 / 20 & 32 / 40 & 128 / 32 \\
		\midrule
		\BN{} & 7.108 & 25.824 & 25.824 & 25.824 & 96.865 \\
		BitNet 1-bit & 19.263 & 78.148 & 78.148 & 78.148 & 282.960 \\
		BitNet b1.58 & 18.485 & 72.882 & 72.874 & 72.863 & 261.260 \\
		MatMul-free LM & 12.656 & 45.422 & 45.422 & 45.422 & 161.606 \\
		Binary Normalized LM & 213.038 & 779.844 & 786.062 & 794.017 & 3239.276 \\
		Transformer & 56.532 & 224.498 & 224.498 & 224.498 & 902.813 \\
		GRU & 54.020 & 217.785 & 217.785 & 217.785 & 872.963 \\
		SSM & 51.853 & 216.574 & 216.574 & 216.574 & 870.394 \\
		Mamba-3 SISO & 82.090 & 280.185 & 280.185 & 280.185 & 1038.985 \\
		PTQ 16-bit & 111.515 & 442.383 & 442.383 & 442.383 & 1780.709 \\
		PTQ 8-bit & 180.120 & 665.059 & 665.059 & 665.059 & 3481.662 \\
		PTQ 4-bit & 249.900 & 1543.803 & 1543.803 & 1543.803 & 6446.958 \\
		PTQ 1-bit & 1348.555 & --- & --- & --- & --- \\
		Ternary \BN{} & 4.855 & --- & --- & --- & --- \\
		\bottomrule
	\end{tabular}
\end{table}

\begin{table}[H]
	\centering\small
	\setlength{\tabcolsep}{6pt}
	\caption{Arithmetic energy breakdown at 128~Mbit / 32M targets on TinyStories ($\mu$J per 128-token pass). ``Core'' covers linear projections, attention/recurrence, and readout; ``Runtime act.'' covers elementwise gating/updates, norms, nonlinearities, causal softmax, and online activation quantization/rescaling.}
	\label{tab:energy-breakdown-128m}
	\begin{tabular}{lrrrr}
		\toprule
		Model & Core ($\mu$J) & Runtime act.\ ($\mu$J) & Total ($\mu$J) & FP share \\
		\midrule
		\BN{} & 92.458 & 4.389 & 96.847 & \textbf{0.0\%} \\
		Ternary \BN{} & 46.908 & 3.530 & 50.438 & \textbf{0.0\%} \\
		MatMul-free LM & 59.561 & 103.902 & 163.464 & 63.6\% \\
		BitNet b1.58 & 228.164 & 32.752 & 260.915 & 96.6\% \\
		BitNet 1-bit & 246.061 & 38.158 & 284.219 & 94.2\% \\
		SSM & 866.997 & 1.142 & 868.139 & 100.0\% \\
		GRU & 862.156 & 9.263 & 871.419 & 100.0\% \\
		Transformer & 881.701 & 21.196 & 902.897 & 100.0\% \\
		Mamba-3 SISO & 1019.095 & 15.533 & 1034.628 & 100.0\% \\
		PTQ 16-bit & 1751.962 & 31.912 & 1783.874 & 100.0\% \\
		PTQ 8-bit & 3427.422 & 44.276 & 3471.698 & 100.0\% \\
		Binary Normalized LM & 3191.630 & 126.643 & 3318.273 & 100.0\% \\
		PTQ 4-bit & 6389.160 & 63.856 & 6453.017 & 100.0\% \\
		\bottomrule
	\end{tabular}
\end{table}

\clearpage
\section{Context-Length Evaluation}
\label{app:context-length}

\paragraph{Checkpoints and evaluation windows.}
We evaluate the 32-Mbit / 8M-target models for \BN{}, FP32 GRU, FP32 matrix SSM, Mamba-3 SISO, MatMul-free LM, BitNet b1.58, and FP32/FP16 RoPE
Transformers. The RoPE Transformers provide positional-encoding
controls alongside the learned-position Transformer used in the main
storage comparison. The BitNet checkpoint uses training batch 8 and
a cosine learning-rate floor of 0.1 times the peak rate. All models
were trained on 128-token windows, giving at most 127 input tokens
for a next-token prediction.

For evaluation, we traverse the full validation stream with
1,025-token windows and stride 1,024, retaining a final partial window.
Adjacent windows share one boundary token, and every validation target
is scored once. States are reset at each window start; position $p$
uses a prefix of $p$ input tokens to predict the next token. Thus
$p\geq128$ evaluates lengths beyond the training horizon. We increase
only the inference length limit, keeping weights, RoPE frequencies,
quantization, and output temperatures unchanged. This evaluation
covers 5,712,638 TinyStories targets and 333,857 WikiText-103 targets.
Individual positions contain 5,578--5,579 and 326--327 targets,
respectively.

\paragraph{Aggregation and interpretation.}
Let $S_p$ be the summed negative log-likelihood and $N_p$ the target
count at position $p$. The mean for positions $a$ through $b$ is
\[
    \overline{\NLL}_{[a,b]}
    =\frac{\sum_{p=a}^{b}S_p}{\sum_{p=a}^{b}N_p}.
\]
The curves in \cref{fig:main-results}c use consecutive 32-position
bins, and \cref{tab:context-length-segments} uses the four listed
segments of the same evaluation windows. Each position scores a
different set of targets, so these aggregates describe predictive
stability with sequence position. The 128-token validation windows in
the main tables use different reset boundaries and therefore give
different NLLs from the first segment here.

\begin{table}[!ht]
    \centering\small
    \setlength{\tabcolsep}{8pt}
    \caption{Token-weighted validation NLL by prefix-length segment in
        the 1,025-token evaluation windows. All checkpoints use the
        32-Mbit / 8M-target setting. Positions 128--1,024 exceed the
        training context range. Bold marks the lowest NLL in each
        dataset and segment.}
    \label{tab:context-length-segments}
    \begin{tabular}{lrrrr}
        \toprule
        Model & 1--127 & 128--256 & 257--512 & 513--1,024 \\
        \midrule
        \multicolumn{5}{l}{\textit{TinyStories}} \\
        \BN{} & \textbf{2.120096} & \textbf{2.060073} & \textbf{2.062350} & \textbf{2.055910} \\
        FP32 GRU & 2.725704 & 2.698555 & 2.695887 & 2.689412 \\
        FP32 matrix SSM & 2.533954 & 2.483490 & 2.481572 & 2.474806 \\
        Mamba-3 SISO & 2.336871 & 2.255803 & 2.255692 & 2.248495 \\
        MatMul-free LM & 2.406562 & 2.352106 & 2.353228 & 2.346779 \\
        BitNet b1.58 & 2.452191 & 2.529590 & 2.875640 & 3.290841 \\
        RoPE Transformer (FP32) & 2.431577 & 3.102711 & 3.736514 & 3.956066 \\
        RoPE Transformer (FP16) & 2.281157 & 2.804637 & 3.402333 & 3.660984 \\
        \midrule
        \multicolumn{5}{l}{\textit{WikiText-103}} \\
        \BN{} & \textbf{3.805603} & \textbf{3.769641} & \textbf{3.806126} & \textbf{3.790808} \\
        FP32 GRU & 4.514070 & 4.499497 & 4.544478 & 4.528169 \\
        FP32 matrix SSM & 4.243503 & 4.222721 & 4.272934 & 4.248699 \\
        Mamba-3 SISO & 4.170970 & 4.132827 & 4.172218 & 4.157633 \\
        MatMul-free LM & 4.082587 & 4.061256 & 4.098821 & 4.081909 \\
        BitNet b1.58 & 4.221112 & 4.278652 & 4.483315 & 4.673450 \\
        RoPE Transformer (FP32) & 4.199885 & 4.535643 & 4.964245 & 5.113432 \\
        RoPE Transformer (FP16) & 4.088728 & 4.584443 & 5.267817 & 5.903255 \\
        \bottomrule
    \end{tabular}
\end{table}

\clearpage
\section{Ablation Protocol and Complete Results}
\label{app:ablation-protocol}

\subsection{Training Protocol}
\label{app:ablation-training}

We conduct controlled ablations on TinyStories (TS) and WikiText-103 (WT) to
examine parameter precision, state resolution, gating structure, and
continuous-state transitions. Unless noted otherwise, we train two-layer GRUs
on random length-128 windows in batches of eight and evaluate each model on
the full validation stream at the end of training. The 8M-target ablations use
7,874 updates for 7,999,984 next-token targets, with model seed 1,
training-window seed 1234, and evaluation seed 4321. Validation uses batch 256
and covers 5,712,638 TinyStories targets and 333,857 WikiText-103 targets.
The shared \BN{} reference uses $H=1440$, binary projections, $Q_s=127$
multi-level discrete states, and both discrete gates on both datasets.

The 8M-target recipes use AdamW with weight decay 0.1 and a full
cosine schedule ending at $2^{-16}$ times the peak learning rate
(\cref{tab:ablation-recipes}). Binary codebook, projection-weight, and
initial-state latent parameters use $\tanh$ surrogates with temperatures of
0.12, 0.18, and 0.12, respectively. Initial states are
$\operatorname{sign}(P)\in\{-1,+1\}$ and the codebook remains tied
and binary. We use STE for discrete operations. Tabulated
storage refers to the packed parameter payload in decimal Mbit.

\begin{table}[!htbp]
    \centering\footnotesize
    \setlength{\tabcolsep}{3pt}
    \caption{Training and scale recipes for the 8M-target ablations.
        $S$ is the candidate divisor, $B_g$ the gate bound, $A$ the
        candidate surrogate temperature, $G$ the gate surrogate
        temperature, and $T_{\rm LM}$ the readout temperature.
        Paired entries give TinyStories / WikiText-103.}
    \label{tab:ablation-recipes}
    \begin{tabular}{@{}lrrrrrrrr@{}}
        \toprule
        Recipe & Peak LR & Warmup & Grad. clip & $S$ & $B_g$ & $A$ & $G$ & $T_{\rm LM}$ \\
        \midrule
        Default & 0.006 & 0 & 5 & 69 & 128 & 7440.803 & 82.714 & 55.942 \\
        Width-scaled (ternary) & 0.006 & 0 & 5 & 59 & 109 / 110 & 6371.923 & 70.832 & 47.906 \\
        Width-scaled (4-bit) & 0.006 & 0 & 5 & 50 & 93 & 5430.455 / 5426.914 & 60.366 / 60.327 & 40.827 / 40.801 \\
        Small-state ($Q_s \le 1$) & 0.0015 & 157 & 1 & 69 & 128 & 58.589 & 82.714 & 55.942 \\
        Small-state ($Q_s = 7$) & 0.0015 & 157 & 1 & 69 & 128 & 410.123 & 82.714 & 55.942 \\
        Stabilized & 0.0015 & 157 & 1 & 128 & 256 & 13803.229 & 165.428 & 55.942 \\
        \bottomrule
    \end{tabular}
\end{table}

\subsection{Forward Arithmetic Energy}
\label{app:ablation-energy}

We apply the same unified 7\,nm full-forward arithmetic cost model
(\cref{app:experimental-protocol,tab:energy-units}) as in \cref{fig:main-results}a
for a batch-one pass over $T=128$ tokens producing all $V$ logits at each position,
$E = E_{\rm core} + E_{\rm elem}$.
At width $H$ with $L=2$ layers, let $g\in\{2,3\}$ denote the number of projection
groups per branch ($g=3$ for a full GRU, $g=2$ with one gate removed). The reduction
counts for the first layer's binary-input projections, the remaining projections, and
the tied codebook readout are
\begin{equation}
    N_1=TgH(H-1), \qquad
    N_s=(2L-1)N_1, \qquad
    N_h=TV(H-1).
\end{equation}
Binary-input reductions cost $c_1=0.000875$\,pJ per addition, and remaining projections
cost $c_a=bc_1$ for discrete states of minimum encoding width $b=\lceil\log_2(2Q_s+1)\rceil$
($b=1$ for Boolean states) or $c_a=0.38$\,pJ for FP32 states. Using native $p$-bit
bit-plane arithmetic for quantized weights (and scaling ternary projection counts by
measured nonzero densities $\rho_1,\rho_s$ from \cref{tab:ablation-ternary-density}),
core projection-and-readout energy in $\mu$J is
\begin{align}
    E_{\rm core,\,int}(p) &= 10^{-6}\big[p(c_1N_1 + c_aN_s) + c_aN_h\big], \\
    E_{\rm core,\,ternary} &= 10^{-6}\big[c_1\rho_1N_1 + c_a(\rho_sN_s+N_h)\big], \\
    E_{\rm core,\,FP32} &= 10^{-6}\big[1.31(2TLgH^2) + 0.38(N_1+N_s) + c_aN_h\big].
\end{align}
For the elementwise term $E_{\rm elem}=10^{-6}TLH\cdot e_{\rm elem}$, exact-bit-width
integer gating and state updates (\cref{app:experimental-protocol}) cost
$e_{\rm elem}=5.585$\,pJ per coordinate-step for a full \BN{} cell ($3.858$\,pJ without the
update gate, $2.929$\,pJ without the reset gate, and $0.169$\,pJ for Boolean threshold/mux).
The 2-, 3-, and 4-bit weight variants include an additional $T\cdot 2\cdot 6H\cdot 1.31\cdot 10^{-6}\,\mu$J
for their per-matrix FP32 projection scales. Continuous-state FP32 GRU updates cost
$2\sigma+\tanh+3\,\text{FP32 MUL}+5\,\text{FP32 ADD}$ ($63.70$\,pJ per coordinate-step),
and binary-weight integer cells with forward sigmoid gates cost
$2\sigma+4\,\text{FP32 MUL}+2\,\text{FP32 ADD}+1\,\text{INT32 MUL}+6\,\text{INT32 ADD}$
($62.13$\,pJ per coordinate-step). Memory traffic, bit packing, and post-logit
sampling softmax remain excluded across all models.

\subsection{Continuous and Integer Transitions Across Budgets}
\label{app:ablation-transitions}

We compare the binary-weight continuous-state model with \BN{} at
8, 32, and 128 Mbit, using 2M, 8M, and 32M training targets,
respectively. At 32~Mbit, both models share width $H=1440$ under the
Default recipe (\cref{tab:ablation-factorial-complete}).
At 8 and 128 Mbit, the continuous models use row-padded binary
payloads and follow the training quotas and optimizer settings in
\cref{tab:target-budgets,tab:integer-configs}, with transition scales
adjusted by the square root of width. Latent parameters use clipping
at 128 Mbit on TinyStories, with the same ratio of 3 as the integer
reference. The other 8- and 128-Mbit continuous runs use unclipped
latent parameters. For the 128-Mbit integer models, we report the
full-stream validation NLL at the final training step.

FP32 projections and floating-point gate/state updates dominate the continuous
models' arithmetic cost in \cref{tab:ablation-transition-configs}, yielding a
$48$--$51\times$ energy overhead relative to \BN{} across all three storage budgets.

\begin{table}[!htbp]
    \centering\small
    \setlength{\tabcolsep}{4pt}
    \caption{Continuous-state and \BN{} validation NLL and unified full-forward
        arithmetic energy across storage budgets. $E$ is estimated forward arithmetic
        energy in $\mu$J. Parameter payloads and energy use the actual width of each
        model.}
    \label{tab:ablation-transition-configs}
    \begin{tabular}{@{}llrrrrrrrr@{}}
        \toprule
        & & \multicolumn{2}{c}{Width $H$} & \multicolumn{2}{c}{Stored Mbit}
            & \multicolumn{2}{c}{NLL} & \multicolumn{2}{c}{$E$ ($\mu$J)} \\
        \cmidrule(lr){3-4}\cmidrule(lr){5-6}\cmidrule(lr){7-8}\cmidrule(l){9-10}
        Budget & Transition & TS & WT & TS & WT & TS & WT & TS & WT \\
        \midrule
        8 Mbit & Integer & 639 & 636 & 7.995168 & 7.991976 & 2.6543 & 4.4805 & 7.106 & 7.108 \\
        & Continuous & 638 & 632 & 8.000000 & 7.911376 & 2.5970 & 4.4530 & 342.517 & 340.395 \\
        \addlinespace
        32 Mbit & Integer (ref.) & 1440 & 1440 & 31.858560 & 31.988160 & 2.1274 & 3.8282 & 25.708 & 25.824 \\
        & Continuous & 1440 & 1440 & 31.858560 & 31.988160 & 2.0617 & 3.7619 & 1279.325 & 1285.624 \\
        \addlinespace
        128 Mbit & Integer & 3070 & 3066 & 127.969880 & 127.931916 & 1.7689 & 3.3508 & 96.847 & 96.865 \\
        & Continuous & 3068 & 3064 & 127.979520 & 127.774928 & 1.7178 & 3.2785 & 4914.098 & 4915.730 \\
        \bottomrule
    \end{tabular}
\end{table}

\subsection{Projection Precision}
\label{app:ablation-weights}

The primary storage sweep compares binary, compact ternary, 2-bit, and 3-bit
projections under a 32-Mbit cap (\cref{tab:ablation-weights}). These
models share the Default recipe, $Q_s=127$ discrete states, and both gates.
Binary weights use row-wise bit packing. Compact ternary weights
use $\{-1,0,+1\}$ and pack five base-3 digits per byte, costing
1.6 bits per weight in complete blocks plus row padding. The 2-bit
and 3-bit formats use evenly spaced levels from $-1$ to $+1$ and
include one FP32 scale each. The supplementary 2-bit-code ternary and 4-bit
variants use the width-dependent Width-scaled (ternary) and Width-scaled
(4-bit) recipes, respectively. The 4-bit format uses 15 symmetric values
$\{k/7:k=-7,\ldots,7\}$.

\Cref{tab:ablation-weights-complete} evaluates all projection formats under
unified native low-bit arithmetic (with zero skipping for ternary weights using
the measured densities in \cref{tab:ablation-ternary-density}). Even under
optimistic bit-plane hardware, storage-matched 2-, 3-, and 4-bit variants
require virtually identical forward energy to 1-bit \BN{} ($25.7$--$27.0\,\mu$J)
at consistently higher validation NLL; at matched width ($H=1440$), 4-bit weights
still cost $3.1\times$ as much arithmetic energy as \BN{} ($80.8\,\mu$J). Evaluating
the 2-, 3-, and 4-bit projections via unoptimized FP32-dequantized matrix
multiplications instead raises their arithmetic energy to $1.5$--$5.4$\,mJ.

\begin{table}[!htbp]
    \centering\small
    \setlength{\tabcolsep}{4pt}
    \caption{Projection precision at matched storage and matched width under
        unified native low-bit arithmetic. All rows use discrete states with
        $Q_s=127$. Binary (ref.) is the shared 8M-target \BN{} reference.}
    \label{tab:ablation-weights-complete}
    \begin{tabular}{@{}lrrrrrrrr@{}}
        \toprule
        & \multicolumn{2}{c}{Width $H$} & \multicolumn{2}{c}{Stored Mbit}
            & \multicolumn{2}{c}{NLL} & \multicolumn{2}{c}{$E$ ($\mu$J)} \\
        \cmidrule(lr){2-3}\cmidrule(lr){4-5}\cmidrule(lr){6-7}\cmidrule(l){8-9}
        Projection & TS & WT & TS & WT & TS & WT & TS & WT \\
        \midrule
        \multicolumn{9}{@{}l}{\textit{Matched storage ($\leq32$ Mbit), Default}} \\
        Binary (ref.) & 1440 & 1440 & 31.858560 & 31.988160 & 2.1274 & 3.8282 & 25.708 & 25.824 \\
        Ternary (compact) & 1170 & 1167 & 31.979424 & 31.978400 & 2.1536 & 3.8662 & 13.737 & 13.931 \\
        2-bit & 1056 & 1056 & 31.878560 & 31.973600 & 2.1749 & 3.8937 & 26.928 & 27.013 \\
        3-bit & 877 & 875 & 31.961920 & 31.977952 & 2.2361 & 3.9957 & 26.179 & 26.146 \\
        \addlinespace
        \multicolumn{9}{@{}l}{\textit{Matched storage ($\leq32$ Mbit), Width-scaled}} \\
        Ternary (2-bit codes) & 1056 & 1056 & 31.878528 & 31.973568 & 2.1671 & 3.8804 & 11.540 & 11.641 \\
        4-bit & 767 & 766 & 31.994912 & 31.953632 & 2.2323 & 3.9687 & 25.704 & 25.706 \\
        \addlinespace
        \multicolumn{9}{@{}l}{\textit{Matched width ($H=1440$), Default}} \\
        Ternary (2-bit codes) & 1440 & 1440 & 56.741760 & 56.871360 & 2.1029 & 3.7999 & 18.050 & 18.720 \\
        4-bit & 1440 & 1440 & 106.508192 & 106.637792 & 2.0915 & 3.7890 & 80.824 & 80.940 \\
        \bottomrule
    \end{tabular}
\end{table}

\begin{table}[!htbp]
    \centering\small
    \caption{Nonzero weight fractions used for ternary projection energy.
        Subscripts 1 and $s$ denote the first-layer binary-input
        projections and the remaining projections, respectively.}
    \label{tab:ablation-ternary-density}
    \begin{tabular}{lrrrr}
        \toprule
        & \multicolumn{2}{c}{TinyStories} & \multicolumn{2}{c}{WikiText-103} \\
        \cmidrule(lr){2-3}\cmidrule(lr){4-5}
        Variant & $\rho_1$ & $\rho_s$ & $\rho_1$ & $\rho_s$ \\
        \midrule
        Compact ternary ($\leq32$ Mbit, Default) & 0.732147 & 0.603447 & 0.744940 & 0.616896 \\
        2-bit ternary ($\leq32$ Mbit, Width-scaled) & 0.711675 & 0.577343 & 0.695989 & 0.579800 \\
        2-bit ternary ($H=1440$, Default) & 0.672387 & 0.555369 & 0.699437 & 0.587383 \\
        \bottomrule
    \end{tabular}
\end{table}

\subsection{Discrete State Range}
\label{app:ablation-states}

The state sweep uses binary weights, $H=1440$, and both gates.
Candidates and updated states use the same alphabet. Both $Q_s=127$
and $Q_s=511$ share the Default recipe in \cref{tab:ablation-recipes},
whereas the Small-state recipes adjust the candidate surrogate temperature $A$
to the smaller state ranges and use a lower peak learning rate, warmup,
and tighter gradient clipping. The gate alphabet remains $\{0,\ldots,127\}$
while the candidate and memory alphabet varies with $Q_s$. Thus this sweep
separates state resolution from gate precision, extending the common-$Q$
presentation in \cref{sec:integer}. The energy model uses the minimum
encoding widths in \cref{tab:ablation-states-complete}.

\begin{table}[!htbp]
    \centering\small
    \caption{State range at fixed width and parameter storage. Bits
        per state coordinate refer to the minimum encoding width. The
        integer evaluation uses int32 tensors.}
    \label{tab:ablation-states-complete}
    \begin{tabular}{lrrrrrrl}
        \toprule
        & & & \multicolumn{2}{c}{NLL} & \multicolumn{2}{c}{$E$ ($\mu$J)} & \\
        \cmidrule(lr){4-5}\cmidrule(lr){6-7}
        Alphabet & Levels & Bits & TS & WT & TS & WT & Recipe \\
        \midrule
        Boolean & 2 & 1 & 2.4916 & 4.2198 & 3.628 & 3.642 & Small-state ($Q_s\le 1$) \\
        $Q_s=1$ & 3 & 2 & 2.4936 & 4.2040 & 8.493 & 8.522 & Small-state ($Q_s\le 1$) \\
        $Q_s=7$ & 15 & 4 & 2.2741 & 3.9964 & 14.232 & 14.290 & Small-state ($Q_s=7$) \\
        $Q_s=127$ (ref.) & 255 & 8 & 2.1274 & 3.8282 & 25.708 & 25.824 & Default \\
        $Q_s=511$ & 1,023 & 10 & 2.1185 & 3.8202 & 31.446 & 31.591 & Default \\
        \bottomrule
    \end{tabular}
\end{table}

\subsection{Update and Reset Gates}
\label{app:ablation-gating}

The cell always writes the candidate without the update gate and
keeps the full recurrent contribution without the reset gate.
The fixed-width WikiText-103 no-reset model uses the Stabilized recipe;
the other fixed-width models use the Default recipe. At matched width,
removing either gate saves about a quarter of the estimated arithmetic energy.
The storage-matched cells use nearly as much energy as the full cell
once widened (\cref{tab:ablation-gates-complete}).

The Stabilized comparison uses its own full-cell result, 2.3829/4.1786, as
the reference for both reduced cells. At matched storage, removing the update
gate increases NLL by 0.2648/0.0071 and removing the reset gate by
0.0837/0.1286. Under the Default recipe, removing the update gate at matched
storage increases NLL by 0.3380/0.2385 relative to the Default full-cell
reference. These comparisons keep each training recipe within its own block.

\begin{table}[!htbp]
    \centering\small
    \setlength{\tabcolsep}{4pt}
    \caption{Gate removal at matched width and matched storage.
        The Stabilized block uses its own full-cell result as the reference.
        The last row shares the matched-width Default full-cell reference.}
    \label{tab:ablation-gates-complete}
    \begin{tabular}{@{}lrrrrrrrr@{}}
        \toprule
        & \multicolumn{2}{c}{Width $H$} & \multicolumn{2}{c}{Stored Mbit}
            & \multicolumn{2}{c}{NLL} & \multicolumn{2}{c}{$E$ ($\mu$J)} \\
        \cmidrule(lr){2-3}\cmidrule(lr){4-5}\cmidrule(lr){6-7}\cmidrule(l){8-9}
        Cell & TS & WT & TS & WT & TS & WT & TS & WT \\
        \midrule
        \multicolumn{9}{@{}l}{\textit{Matched width ($H=1440$), Default (WT no-reset: Stabilized)}} \\
        Full cell (ref.) & 1440 & 1440 & 31.858560 & 31.988160 & 2.1274 & 3.8282 & 25.708 & 25.824 \\
        No update gate & 1440 & 1440 & 23.564160 & 23.693760 & 2.4553 & 4.0863 & 19.269 & 19.385 \\
        No reset gate & 1440 & 1440 & 23.564160 & 23.693760 & 2.2911 & 4.4427 & 18.927 & 19.043 \\
        \addlinespace
        \multicolumn{9}{@{}l}{\textit{Matched storage ($\leq32$ Mbit), Stabilized}} \\
        Full cell & 1440 & 1440 & 31.858560 & 31.988160 & 2.3829 & 4.1786 & 25.708 & 25.824 \\
        No update gate & 1720 & 1712 & 31.998880 & 31.894560 & 2.6477 & 4.1857 & 25.714 & 25.656 \\
        No reset gate & 1720 & 1712 & 31.998880 & 31.894560 & 2.4666 & 4.3072 & 25.305 & 25.248 \\
        \addlinespace
        \multicolumn{9}{@{}l}{\textit{Matched storage ($\leq32$ Mbit), Default}} \\
        No update gate & 1720 & 1712 & 31.998880 & 31.894560 & 2.4654 & 4.0668 & 25.714 & 25.656 \\
        \bottomrule
    \end{tabular}
\end{table}

\subsection{Projection and Transition Controls}
\label{app:ablation-factorial}

We cross FP32 and binary projection weights with continuous and
integer transitions at fixed width and at matched storage
(\cref{tab:ablation-factorial-complete}). All variants share a
two-layer, bias-free reset-after topology with both gates, a tied
binary codebook, and binary initial-state parameters. FP32
projection weights are initialized with standard deviation 1 to
match the variance of binary weights, and all configurations use
the Default recipe and scales.

The continuous-state variants use continuous candidates and hidden
states in $[-127,127]$ with sigmoid gates, whereas the discrete-state
variants use discrete states in $\{-127,\ldots,127\}$ with discrete gates
by default. For gate preactivation $a$, the normalized gate functions are
\begin{align}
    g_{\rm sigmoid}(a)&=\sigma(a/G),
        \qquad G\simeq82.713885,\\
    g_{\rm hard}(a)&=\frac{1}{127}\clip_{[0,127]}\!\left(
        \round\!\left(\frac{127(a+128)}{256}\right)\right).
\end{align}
The binary-weight discrete-state variant with sigmoid gates uses the same
forward sigmoid as the continuous-state models while retaining rounded reset
products, candidates, and state updates. The hard gate uses the sigmoid as
a surrogate in backpropagation. Under unified full-forward accounting,
replacing \BN{}'s discrete gates with FP32 sigmoids increases forward
arithmetic energy by $1.8\times$ ($25.7$ to $46.5\,\mu$J on TinyStories)
without consistent predictive gains.

\begin{table}[!htbp]
    \centering\small
    \setlength{\tabcolsep}{4pt}
    \caption{Projection and transition controls at matched width
        ($H=1440$) and at matched storage ($\leq32$ Mbit). The
        storage comparison contrasts the two $H=282$ FP32 models
        against the three $H=1440$ binary-weight models.
        Binary (ref.) / Integer / Hard is the shared \BN{} reference.}
    \label{tab:ablation-factorial-complete}
    \begin{tabular}{@{}lllrrrrrrr@{}}
        \toprule
        & & & & \multicolumn{2}{c}{Stored Mbit}
            & \multicolumn{2}{c}{NLL} & \multicolumn{2}{c}{$E$ ($\mu$J)} \\
        \cmidrule(lr){5-6}\cmidrule(lr){7-8}\cmidrule(l){9-10}
        Projection & State & Gates & $H$ & TS & WT & TS & WT & TS & WT \\
        \midrule
        FP32 & FP32 & Sigmoid & 1440 & 803.237760 & 803.367360 & 2.3068 & 4.0413 & 5753.413 & 5759.712 \\
        Binary & FP32 & Sigmoid & 1440 & 31.858560 & 31.988160 & 2.0617 & 3.7619 & 1279.325 & 1285.624 \\
        FP32 & Integer & Hard & 1440 & 803.237760 & 803.367360 & 2.2446 & 3.9737 & 5390.195 & 5390.311 \\
        Binary (ref.) & Integer & Hard & 1440 & 31.858560 & 31.988160 & 2.1274 & 3.8282 & 25.708 & 25.824 \\
        Binary & Integer & Sigmoid & 1440 & 31.858560 & 31.988160 & 2.1227 & 3.8400 & 46.541 & 46.657 \\
        \midrule
        FP32 & FP32 & Sigmoid & 282 & 31.932288 & 31.958208 & 3.0412 & 4.8627 & 278.833 & 280.064 \\
        FP32 & Integer & Hard & 282 & 31.932288 & 31.958208 & 3.8115 & 5.4289 & 207.889 & 207.912 \\
        \bottomrule
    \end{tabular}
\end{table}

At the narrower FP32 width, the continuous transition gives lower
NLL on both datasets.

\clearpage
\section{Mechanistic Analysis Details}
\label{app:mechanism}

\subsection{Checkpoint and Metrics}
\label{app:mech-setup}

All mechanistic experiments probe the TinyStories 128-Mbit / 32M-target \BN{} checkpoint ($H=3070$, $L=2$, $Q=127$, $127{,}969{,}880$ parameter bits, $S=101$, $B_g=192$, $T_{\rm LM}=93.333$), trained for $31{,}496$ steps ($31{,}999{,}936$ targets) to full-stream validation NLL $1.7689$ (PPL $5.8642$, accuracy $57.36\%$). Inputs use the shared $4{,}842$-token pruned GPT-2 byte-level BPE vocabulary under exact integer forward evaluation; prefixes start from the trained binary initial states and shared continuations run under teacher forcing.

For binary token embeddings $E_u,E_v\in\{-1,+1\}^H$, normalized Hamming distance is $d_{\rm Ham}(u,v)=\frac{1}{H}\sum_{j=1}^H\mathbf{1}[E_{u,j}\ne E_{v,j}]$, with bipolar cosine similarity $\cos(E_u,E_v)=1-2d_{\rm Ham}(u,v)$. Between two trajectories with layer-$l$ discrete states $h^{(l)},h'^{(l)}\in\{-Q,\ldots,Q\}^H$, we measure layer-averaged normalized $L_1$ state distance $d_s(h,h')=\frac{1}{L}\sum_{l=1}^L\frac{\|h^{(l)}-h'^{(l)}\|_1}{2QH}$ and full-vocabulary prediction Jensen--Shannon divergence $\mathrm{JS}(p,p')$ in nats.

\subsection{Binary Codebook Probes}
\label{app:mech-codebook}

\begin{figure}[!htbp]
    \centering
    \includegraphics[width=0.92\textwidth]{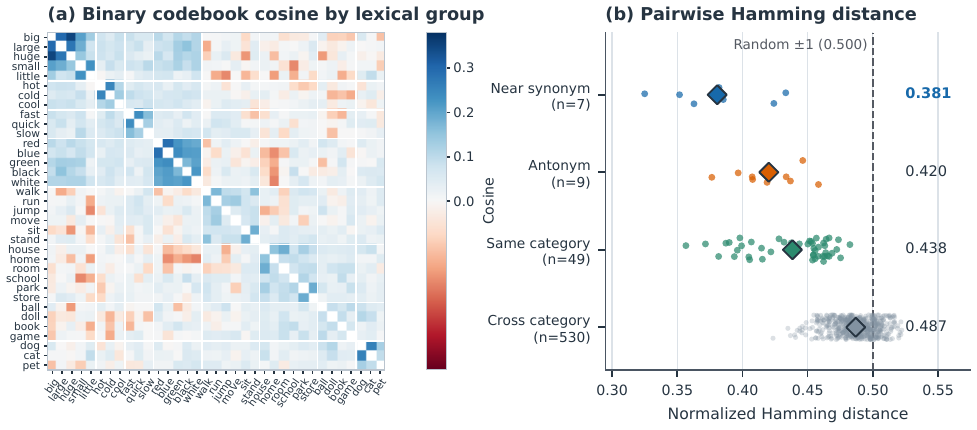}
    \caption{\textbf{Complete binary codebook similarity and 595-pair Hamming distances.} \textbf{(a)}~Pairwise cosine similarity across $35$ space-prefixed single tokens grouped by semantic category. \textbf{(b)}~Pairwise Hamming distributions and means relative to the $0.500$ random $\pm1$ baseline.}
    \label{fig:app-mech-codebook}
\end{figure}

We examine $35$ space-prefixed single-token words across eight semantic categories (size, temperature, speed, color, movement, buildings/places, play objects, and pets), giving $595$ word pairs (\cref{fig:app-mech-codebook}, \cref{tab:app-mech-lexical}). We also compute cosine nearest neighbors over all $1{,}934$ space-prefixed alphabetic tokens with frequency at least $500$ in the TinyStories training split (\cref{tab:app-mech-neighbors}).

\begin{table}[!htbp]
\centering\small
\setlength{\tabcolsep}{7pt}
\caption{Normalized Hamming distances across $595$ word pairs from $35$ space-prefixed single tokens, compared with $64$ random $\pm1$ codebooks at $H=3070$.}
\label{tab:app-mech-lexical}
\begin{tabular}{@{}lrrr@{}}
\toprule
Pair type & Pairs & Mean Hamming $\downarrow$ & SD \\
\midrule
Near synonym & 7 & \textbf{0.381} & 0.036 \\
Antonym & 9 & 0.420 & 0.024 \\
Same category (excl.\ syn./ant.) & 49 & 0.438 & 0.031 \\
Cross category & 530 & 0.487 & 0.017 \\
Random $\pm1$ reference (64 draws) & --- & 0.500 & --- \\
\bottomrule
\end{tabular}
\end{table}

\begin{table}[!htbp]
\centering\small
\setlength{\tabcolsep}{6pt}
\caption{Top-4 cosine nearest neighbors in the 1-bit codebook $E\in\{-1,+1\}^{V\times 3070}$ among $1{,}934$ frequent space-prefixed alphabetic tokens.}
\label{tab:app-mech-neighbors}
\begin{tabular}{@{}lllll@{}}
\toprule
Anchor & Neighbor 1 (cos.) & Neighbor 2 (cos.) & Neighbor 3 (cos.) & Neighbor 4 (cos.) \\
\midrule
\texttt{small} & \texttt{little} (0.229) & \texttt{big} (0.207) & \texttt{young} (0.187) & \texttt{large} (0.184) \\
\texttt{fast} & \texttt{quick} (0.236) & \texttt{speed} (0.193) & \texttt{slow} (0.162) & \texttt{quickly} (0.160) \\
\texttt{red} & \texttt{blue} (0.287) & \texttt{green} (0.225) & \texttt{black} (0.201) & \texttt{white} (0.190) \\
\texttt{dog} & \texttt{cat} (0.257) & \texttt{rat} (0.180) & \texttt{human} (0.175) & \texttt{Re} (0.163) \\
\texttt{walk} & \texttt{run} (0.169) & \texttt{running} (0.163) & \texttt{went} (0.160) & \texttt{drive} (0.159) \\
\texttt{house} & \texttt{room} (0.186) & \texttt{town} (0.173) & \texttt{door} (0.173) & \texttt{home} (0.152) \\
\texttt{ball} & \texttt{football} (0.220) & \texttt{string} (0.185) & \texttt{club} (0.163) & \texttt{object} (0.162) \\
\bottomrule
\end{tabular}
\end{table}

\subsection{Prefix Perturbation Probes}
\label{app:mech-prefixes}

\begin{figure}[!htbp]
    \centering
    \includegraphics[width=0.98\textwidth]{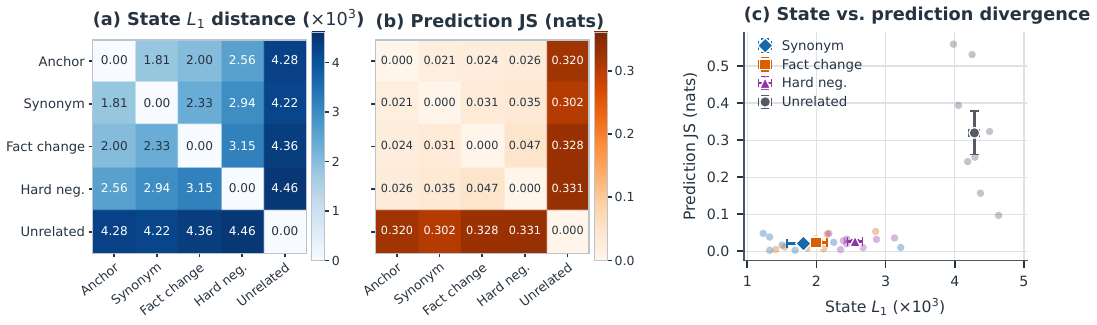}
    \caption{\textbf{Full pairwise state distance and prediction divergence matrices across eight prefix groups.} Mean sentence-end matrices of \textbf{(a)}~normalized discrete state $L_1$ distance ($\times 10^3$) and \textbf{(b)}~full-vocabulary prediction JS divergence (nats). \textbf{(c)}~Individual pairs (faded dots) and group means ($\pm 1\text{ SEM}$).}
    \label{fig:app-mech-prefixes}
\end{figure}

Eight prefix groups (\texttt{size}, \texttt{home}, \texttt{speed}, \texttt{speech}, \texttt{location}, \texttt{seeing}, \texttt{sharing}, \texttt{temperature}) each pair an anchor sentence with a synonym rewrite, a changed fact, a high-overlap hard negative (negation or role reversal), and an unrelated sentence; \cref{tab:app-mech-prefix-examples} gives three representative groups. Across all eight groups (\cref{tab:mech-prefixes}, \cref{fig:app-mech-prefixes}), discrete state distance increases monotonically from synonyms to changed facts, hard negatives, and unrelated sentences both before and after the sentence-final period. In an auxiliary $64$-pair matched-position control differing by a single content token, predictions diverge under fact-relevant queries ($0.0523$ vs.\ $0.0316$ nats) while staying nearly identical on neutral continuations ($\approx 0.021$ nats).

\begin{table}[!htbp]
\centering\footnotesize
\setlength{\tabcolsep}{5pt}
\caption{Representative sentence-prefix probe groups.}
\label{tab:app-mech-prefix-examples}
\begin{tabular}{@{}llll@{}}
\toprule
Perturbation & Speech & Sharing & Speed \\
\midrule
Anchor & ``Sam wanted to talk to his mom.'' & ``Sara gave her friend a gift.'' & ``The dog ran very fast.'' \\
Synonym & ``Sam wanted to speak to his mom.'' & ``Sara gave her friend a present.'' & ``The dog ran very quickly.'' \\
Changed fact & ``Sam wanted to talk to his dad.'' & ``Sara gave her friend a kiss.'' & ``The dog ran very slowly.'' \\
Hard negative & ``Sam did not want to talk to his mom.'' & ``Sara got a gift from her friend.'' & ``The dog could not run very fast.'' \\
Unrelated & ``The little dog chased a ball.'' & ``The blue car went down the road.'' & ``Sam looked for his book.'' \\
\bottomrule
\end{tabular}
\end{table}

\subsection{Counterfactual Recall Probes}
\label{app:mech-recall}

\begin{figure}[!htbp]
    \centering
    \includegraphics[width=0.98\textwidth]{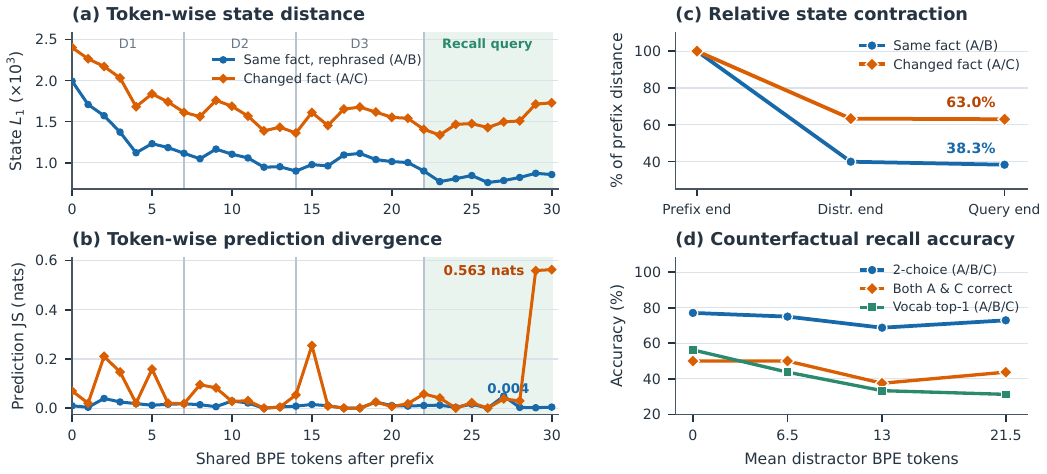}
    \caption{\textbf{Counterfactual recall trajectories, state contraction, and accuracy across distractor lengths.}
    \textbf{(a--b)}~Token-by-token discrete state distance and next-token prediction JS divergence for the held-out \texttt{ball}/\texttt{doll} triplet across three shared distractors (\texttt{D1--D3}) and the recall query (shaded).
    \textbf{(c)}~Mean relative state distance across all $16$ held-out triplets from prefix end to query end.
    \textbf{(d)}~Held-out two-choice, bidirectional ($A\&C$), and full-vocabulary top-1 recall accuracy versus mean distractor length.}
    \label{fig:app-mech-recall}
\end{figure}

The recall benchmark spans eight task families---three color tasks (\texttt{color\_ball}, \texttt{color\_car}, \texttt{color\_doll}), two location tasks (\texttt{location\_box}, \texttt{location\_place}), \texttt{name}, \texttt{pet}, and \texttt{object}---with two discovery and two held-out counterfactual triplets $(A,B,C)$ per family ($16$ triplets per split). The representative held-out \texttt{ball}/\texttt{doll} case pairs $A$ (``Anna had a new ball.''), $B$ (``Anna got a new ball.''), and $C$ (``Anna had a new doll.''), followed by $0$--$3$ shared distractors (``It was a sunny day. A bird was singing. The wind blew softly.'') and the query ``Then Anna picked up the new''. Across $0$--$3$ distractors (\cref{fig:app-mech-recall}, \cref{tab:app-mech-recall}), paraphrased histories ($A/B$) contract to $38.3\%$ of their post-prefix state distance whereas changed-fact histories ($A/C$) retain $63.0\%$. Entity and name probes (\texttt{ball}/\texttt{doll}, \texttt{Tom}/\texttt{Ben}) maintain reliable bidirectional recall across distractors, whereas color attributes are more sensitive to corpus unigram priors, accounting for most of the drop in aggregate top-1 recall as distractor length grows (\cref{fig:app-mech-recall}d).

\begin{table}[!htbp]
\centering\small
\setlength{\tabcolsep}{6pt}
\caption{Counterfactual recall across $0$--$3$ shared distractor sentences on discovery ($16$ triplets) and held-out ($16$ triplets) splits.}
\label{tab:app-mech-recall}
\begin{tabular}{@{}lrrrrrr@{}}
\toprule
Split / Distractors & Mean distr.\ tokens & 2-choice ($A/B/C$) & Both $A\&C$ correct & Vocab top-1 ($A/B/C$) & Mean margin (nats) \\
\midrule
\multicolumn{6}{@{}l}{\textit{Discovery split ($16$ triplets)}} \\
0 distractors & 0.0 & 75.0\% & 43.8\% & 56.3\% & 1.726 \\
1 distractor & 5.5 & 75.0\% & 43.8\% & 45.8\% & 1.788 \\
2 distractors & 11.0 & 77.1\% & 43.8\% & 41.7\% & 1.760 \\
3 distractors & 21.0 & 75.0\% & 43.8\% & 35.4\% & 1.554 \\
\addlinespace
\multicolumn{6}{@{}l}{\textit{Held-out split ($16$ triplets)}} \\
0 distractors & 0.0 & 77.1\% & 50.0\% & 56.3\% & 1.725 \\
1 distractor & 6.5 & 75.0\% & 50.0\% & 43.8\% & 1.639 \\
2 distractors & 13.0 & 68.8\% & 37.5\% & 33.3\% & 1.605 \\
3 distractors & 21.5 & 72.9\% & 43.8\% & 31.3\% & 1.621 \\
\bottomrule
\end{tabular}
\end{table}

\subsection{Gate Statistics and Causal Interventions}
\label{app:mech-interventions}

\begin{figure}[!htbp]
    \centering
    \includegraphics[width=0.98\textwidth]{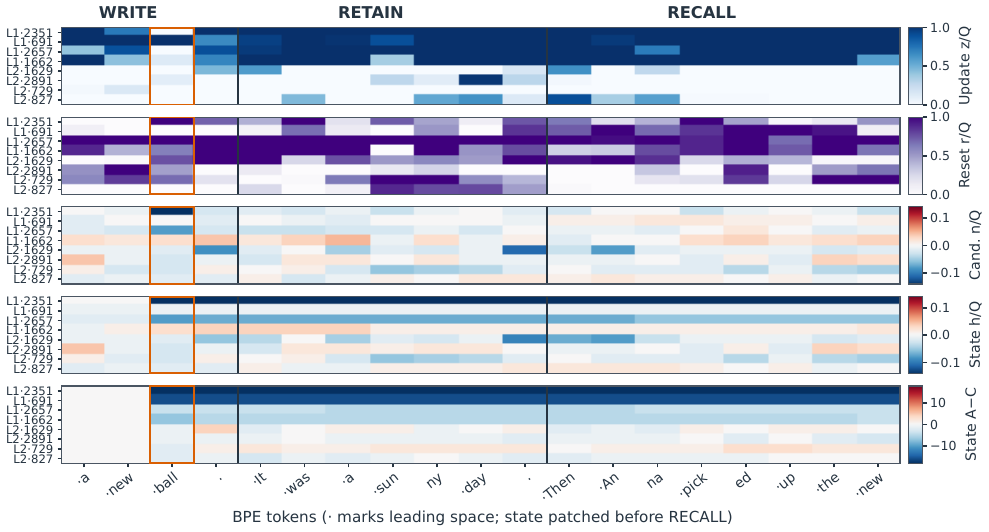}
    \caption{\textbf{Coordinate-level gate, candidate, and state trajectories across \texttt{WRITE}, \texttt{RETAIN}, and \texttt{RECALL}.}
    Top four discovery-ranked coordinates per layer on the held-out \texttt{ball} vs.\ \texttt{doll} probe (with donor coordinates patched prior to \texttt{RECALL} to illustrate downstream readout). At the fact token (\texttt{\textvisiblespace ball}, outlined), \texttt{L1\textperiodcentered2351} opens its update gate ($z_t=0$) to write $-18$ vs.\ $0$ and locks ($z_t=Q$) across the distractor.}
    \label{fig:app-mech-gates}
\end{figure}

\Cref{fig:app-mech-gates} visualizes coordinate-level gate, candidate, and state trajectories across the \texttt{WRITE}, \texttt{RETAIN}, and \texttt{RECALL} phases for the top four discovery-ranked coordinates per layer in \texttt{ball} versus \texttt{doll}; \cref{tab:app-mech-gates} summarizes natural gate and state retention rates over all $16$ held-out $A/C$ contexts at one distractor. At the informative token (\texttt{\textvisiblespace ball}), coordinate \texttt{L1\textperiodcentered2351} opens its update gate ($z_t=0$) to write $-18$ versus $0$, then clamps shut ($z_t=Q$) across the sentence-final period and the entire distractor sentence to preserve the state difference bit-for-bit. Across all coordinates, state invariance ($h_t=h_{t-1}$, $44.3\%$ during retention) exceeds exact gate locking ($z_t=Q$, $13.7\%$) because rounding or matching candidates can also leave discrete state coordinates unchanged.

\begin{figure}[!htbp]
    \centering
    \includegraphics[width=0.98\textwidth]{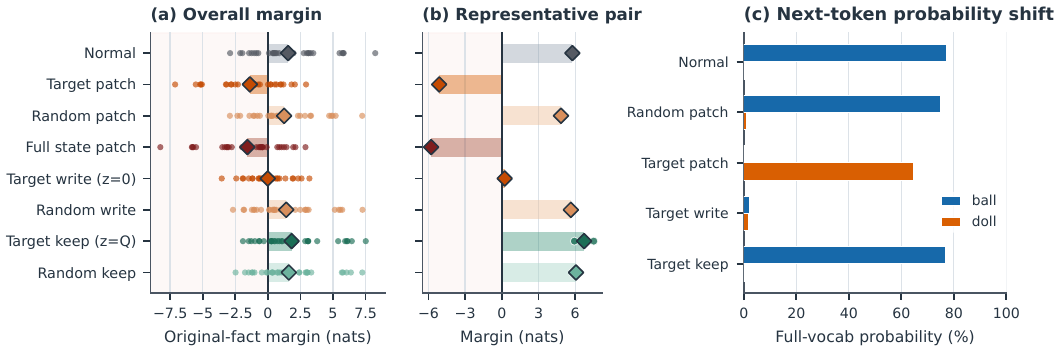}
    \caption{\textbf{Per-direction counterfactual margins and probability shifts under $10\%$ interventions ($k=307$ per layer).} \textbf{(a)}~Original-fact margins across all $32$ held-out directions (individual dots) and means (diamonds/bars). \textbf{(b)}~Held-out \texttt{ball}/\texttt{doll} bidirectional margins. \textbf{(c)}~Full-vocabulary next-token probabilities under \texttt{ball}$\to$\texttt{doll}.}
    \label{fig:app-mech-interventions}
\end{figure}

For causal interventions (\cref{fig:app-mech-interventions}, \cref{tab:app-mech-case,tab:app-mech-interventions}), coordinates are ranked per family and layer by mean discovery-split $|h_A-h_C|$ after one distractor and applied without refitting to all $32$ held-out counterfactual directions ($24$ baseline-correct; $8/16$ held-out pairs are baseline-correct in both directions, setting a $16/24$ ceiling for full-state replacement). Random controls average $32$ equal-sized coordinate subsets per direction.

\begin{table}[!htbp]
\centering\small
\setlength{\tabcolsep}{7pt}
\caption{Natural gate and state behavior across $16$ held-out $A/C$ contexts ($1$ distractor, aggregated over tokens $\times$ coordinates $\times$ both layers).}
\label{tab:app-mech-gates}
\begin{tabular}{@{}lrrrr@{}}
\toprule
Phase & Exact keep ($z_t=Q$) & Exact write ($z_t=0$) & Unchanged ($h_t=h_{t-1}$) & Unchanged with $z_t\ne Q$ \\
\midrule
Write (fact token) & 10.0\% & 49.5\% & 41.3\% & 31.3\% \\
Retain (distractor) & 13.7\% & 45.6\% & 44.3\% & 30.7\% \\
Recall (query) & 12.8\% & 44.1\% & 44.2\% & 31.4\% \\
\bottomrule
\end{tabular}
\end{table}

\begin{table}[!htbp]
\centering\small
\setlength{\tabcolsep}{7pt}
\caption{Held-out counterfactual \texttt{ball}/\texttt{doll} probabilities ($k=307$ per layer, after 1 distractor).}
\label{tab:app-mech-case}
\begin{tabular}{@{}lrr@{}}
\toprule
Condition & $P(\texttt{ball})$ (\%) & $P(\texttt{doll})$ (\%) \\
\midrule
Normal ($A$: \texttt{ball}) & 77.28 & 0.23 \\
Normal ($C$: \texttt{doll}) & 0.26 & 78.97 \\
Target state patch ($A \leftarrow C$) & 0.36 & \textbf{64.71} \\
Target force write $z_t=0$ ($A$) & 1.95 & 1.79 \\
\bottomrule
\end{tabular}
\end{table}

\begin{table}[H]
\centering\small
\setlength{\tabcolsep}{7pt}
\caption{Causal state patching and gate-clamping interventions across all $32$ held-out counterfactual directions ($24$ baseline-correct directions).}
\label{tab:app-mech-interventions}
\begin{tabular}{@{}lrrr@{}}
\toprule
Intervention & Coords / layer & Mean margin (nats) & Baseline correct $\to$ alt.\ wins \\
\midrule
No intervention & 0 & $+1.566$ & $0/24$ \\
Targeted state patch & 8 ($0.26\%$) & $\mathbf{-0.869}$ & $\mathbf{12/24}$ \\
Random state patch & 8 ($0.26\%$) & $+1.531$ & $9/768$ (1.2\%) \\
Targeted state patch & 307 ($10\%$) & $\mathbf{-1.377}$ & $\mathbf{13/24}$ \\
Random state patch & 307 ($10\%$) & $+1.253$ & $49/768$ (6.4\%) \\
Full state patch & 3,070 ($100\%$) & $-1.566$ & $16/24$ \\
Targeted force write ($z_t=0$) & 307 ($10\%$) & $-0.001$ & $10/24$ \\
Random force write ($z_t=0$) & 307 ($10\%$) & $+1.414$ & $39/768$ (5.1\%) \\
Targeted force keep ($z_t=Q$) & 307 ($10\%$) & $+1.831$ & $1/24$ \\
Random force keep ($z_t=Q$) & 307 ($10\%$) & $+1.617$ & $27/768$ (3.5\%) \\
\bottomrule
\end{tabular}
\end{table}

\end{document}